\documentclass[11pt]{article}

\usepackage[preprint]{acl}

\usepackage{times}
\usepackage{latexsym}

\usepackage[T1]{fontenc}

\usepackage[utf8]{inputenc}

\usepackage{microtype}

\usepackage{inconsolata}

\usepackage{graphicx}
\usepackage{pifont}

\title{EffConf: Efficient Confidence Calibration for Large Language Models}

\author{\begin{tabular}[t]{@{}c@{\hspace{4em}}c@{}}
  \normalfont\textbf{Zihan Zhu} & \normalfont\textbf{Qiongkai Xu} \\
  \normalfont School of Computing, FSE & \normalfont School of Computing, FSE \\
  \normalfont Macquarie University, Sydney, Australia & \normalfont Macquarie University, Sydney, Australia \\
  \normalfont\texttt{zihan.zhu1@hdr.mq.edu.au} & \normalfont\texttt{qiongkai.xu@mq.edu.au}
  \end{tabular}}

\usepackage{stmaryrd}
\usepackage{amsfonts}
\usepackage{amssymb}
\usepackage{amsmath}
\usepackage{stmaryrd}
\usepackage{bbm}
\usepackage{booktabs}
\usepackage{xspace}
\usepackage{xcolor}
\usepackage{multirow}
\usepackage{graphicx}
\usepackage[most]{tcolorbox}
\usepackage{makecell}
\usepackage{dblfloatfix}
\usepackage[table]{xcolor}
\usepackage{etex}
\tcbuselibrary{listings,breakable}

\usepackage{algorithm}
\usepackage{algpseudocode}
\algrenewcommand\algorithmicrequire{\textbf{Input:}}
\algrenewcommand\algorithmicensure{\textbf{Output:}}

\newcommand{\tokenhl}[2]{%
  \begingroup
  \setlength{\fboxsep}{1pt}%
  \colorbox{#1}{\strut\ttfamily\footnotesize #2}%
  \endgroup
}

\newcommand{\tokenlabel}[2]{%
  \begingroup
  \setlength{\fboxsep}{0.5pt}%
  \colorbox{#1}{\strut\textbf{#2}}%
  \endgroup
}

\def\ourmethod{EffConf\xspace}

\def\eg{{\em e.g.,}\xspace}
\def\ie{{\em i.e.,}\xspace}
\def\versus{\textit{vs.}\xspace}

\usepackage{needspace}

\definecolor{lastqcolor}{HTML}{FBD5B9}
\definecolor{firstacolor}{HTML}{CAB6FA}
\definecolor{firstexactcolor}{HTML}{FAD3E4}
\definecolor{lastexactcolor}{HTML}{FAD76E}
\definecolor{lastacolor}{HTML}{A9EAB6}
\definecolor{confcolor}{HTML}{D1E6FC}

\definecolor{lightblue}{HTML}{D1E6FC}

\tcbset{
  promptbase/.style={
    enhanced,
    breakable,
    colback=gray!3,
    colframe=gray!45,
    coltitle=black,
    fonttitle=\bfseries,
    boxrule=0.5pt,
    arc=2pt,
    left=6pt,
    right=6pt,
    top=6pt,
    bottom=6pt,
    listing only,
    listing options={
      basicstyle=\ttfamily\footnotesize,
      breaklines=true,
      breakatwhitespace=true,
      columns=fullflexible,
      keepspaces=true,
      showstringspaces=false,
      escapeinside={(*@}{@*)}
    }
  }
}

\newtcblisting[auto counter]{promptbox}[2][]{%
  promptbase,
  title={Prompt~\thetcbcounter: #2},
  #1
}

\newtcblisting[auto counter]{examplebox}[2][]{%
  promptbase,
  title={Example~\thetcbcounter: #2},
  #1
}

\begin{document}
\maketitle
\begin{abstract}

Enabling large language models (LLMs) to accurately express confidence in their answers is essential for reliable decision-making, yet current LLMs often verbalize high confidence in incorrect answers. Confidence calibration aims to address this mismatch, but a practical calibrator should also be (1) \textit{efficient}, adding negligible cost to every query, and (2) \textit{broadly applicable} to both white-box and black-box LLMs, since many of the most capable models are accessible only through APIs. Existing calibration methods do not jointly satisfy these properties: they either probe or fine-tune the LLM, which requires white-box access, or rely on multiple inference passes per query. We propose \textbf{\ourmethod}, an efficient calibration framework that leverages signals extracted when the LLM generates its verbalized \textit{confidence token}: the confidence logit vector or hidden state for white-box LLMs, and the confidence log-probability vector returned by APIs for black-box LLMs. These signals come from standard generation, allowing \ourmethod to operate without fine-tuning or additional inference passes. Experiments across five LLMs and five question-answering benchmarks show that \ourmethod generally outperforms strong baselines, remains effective with limited training data, and generalizes well to out-of-distribution datasets.

\end{abstract}

\section{Introduction}

Large Language Models (LLMs) have demonstrated strong capabilities in text generation, reasoning, and decision-making, driving their adoption in high-stakes domains such as healthcare diagnostics~\cite{qiu2024llm} and financial analysis~\cite{yu2024fincon}. Despite these advances, LLMs can still generate inaccurate or fabricated responses, and often fail to express their confidence faithfully~\cite{kapoor2024large, groot2024overconfidence, chhikaramind}. In such applications, these failures (\eg overconfident errors) can carry severe consequences, from life-threatening misdiagnoses to substantial financial losses. 

This challenge has motivated a body of work on LLM \textit{confidence calibration}, which aims to align a model's confidence estimates with its empirical probability of correctness. Beyond calibration quality, a practical calibrator should also have two properties: (1) it should be efficient, adding negligible inference cost and avoiding multiple LLM inference passes per query; and (2) it should be applicable to both white-box and black-box LLMs, since many of the most capable models are accessible only through restricted APIs that expose top-ranked log-probabilities but not internal states.

Existing calibration methods do not jointly satisfy these properties. Training-based methods such as SaySelf~\cite{xu2024sayself} and ConfTuner~\cite{liconftuner} fine-tune the LLM's parameters to produce better-calibrated verbalized confidence, while probing methods~\cite{liu2024uncertaintyestimationquantificationllms, orgad2025llms} train classifiers on the LLM's hidden states to predict correctness; both require white-box access. Training-free methods such as P(True)~\cite{kadavath2022language} and Ensemble~\cite{xiongcan} avoid parameter access but require additional inference passes per query.

To close this gap, we propose \textbf{\ourmethod}, an efficient calibration framework that trains calibrators on signals extracted at the LLM's confidence token generation step. Each calibrator takes one of three input representations: the \textit{confidence logit vector} (white-box) or the \textit{confidence log-probability vector} (black-box), both of which capture the probability distribution over candidate confidence tokens; or the \textit{hidden state} (white-box) from which the confidence token is predicted. The calibrator (either a logistic regression or an MLP) then maps this representation to a calibrated confidence score. Across all variants, the calibrator adds only negligible overhead to standard LLM inference. Our experiments (Section~\ref{sec:results}) further show that these calibrators remain effective with limited labeled data and generalize well to out-of-distribution (OOD) datasets.

Our main contributions are as follows:
\begin{itemize}

    \item We propose \ourmethod, an efficient framework that improves the calibration of LLM verbalized confidence with negligible inference cost and applies to both white-box and black-box LLMs.

    \item We compare \ourmethod with several baselines on calibration effectiveness, training data scale, and sensitivity to the training distribution. We also analyze how the token position used for signal extraction affects calibration.

    \item Extensive experiments across five LLMs and five benchmarks show that \ourmethod substantially improves OOD calibration over strong baselines and remains effective with only a few hundred labeled examples.

\end{itemize}

\section{Related Work}
\label{sec:related}

LLMs often produce incorrect or hallucinated content while reporting high confidence~\cite{ji2023survey, groot2024overconfidence, chhikaramind}. Such overconfidence undermines user trust and hinders the safe deployment of LLMs, motivating a growing body of work on \textit{confidence calibration}, which aims to align a model's confidence estimates with its actual probability of correctness. Existing calibration methods for LLMs can be broadly divided into two categories: training-free and training-based.

Training-free methods typically require additional inference passes or multiple sampled responses to calibrate the model's confidence. Early work by \citet{kadavath2022language} prompts the LLM to assess its own answer in a True/False format and uses the probability assigned to the ``True'' token as an estimate of correctness, known as P(True). \citet{xiongcan} propose a framework that combines different prompting, sampling, and aggregation strategies, where confidence is estimated from the consistency of multiple sampled responses to the same query. Observing that base LLMs are often well calibrated, BaseCal-ReEval~\cite{tan2026basecal} first obtains a response from the instruct LLM, then re-feeds the same input sequence through the base LLM and uses the probabilities the base model assigns to the instruct model's response tokens as the confidence score.

Recently, several training-based approaches directly fine-tune LLMs for better calibration. \citet{xu2024sayself} propose SaySelf, which trains models to produce fine-grained confidence estimates alongside self-reflective rationales, using reinforcement learning to penalize overconfidence on incorrect answers. \citet{stengel2024lacie} develop LACIE, which fine-tunes a speaker on preference data with direct preference optimization in a speaker--listener framework. More recently, \citet{liconftuner} introduce ConfTuner, which fine-tunes LLMs with a tokenized Brier score, a proper scoring rule that incentivizes confidence tokens reflecting the true likelihood of correctness, and report improvements over both SaySelf and LACIE.

Rather than fine-tuning the LLM itself, probing methods train a classifier on a model's intermediate activations at a specific layer and token position to predict correctness. Most existing work probes the first or last tokens of the question or the answer~\cite{slobodkin-etal-2023-curious,liu2024uncertaintyestimationquantificationllms}, or the exact answer tokens~\cite{orgad2025llms}, whose modification would alter the answer's correctness. BaseCal-Proj~\cite{tan2026basecal} instead learns a projection layer that maps the instruct LLM's final-layer hidden states at each answer token position into the base LLM's representation space.

However, none of these approaches is both efficient and applicable to black-box LLMs. Training-free methods often require additional inference passes per query, which increases deployment cost. Training-based methods require fine-tuning or access to model parameters and hidden states, making them incompatible with black-box settings, where only API access (\ie top-ranked log-probabilities) is available. In this paper, we propose \textbf{\ourmethod}, an efficient calibration framework that uses signals extracted at the confidence token generation step. Our method supports both white-box and black-box LLMs while adding negligible cost beyond standard LLM inference.

\section{Methodology}

\begin{figure*}[t]
  \includegraphics[width=\linewidth]{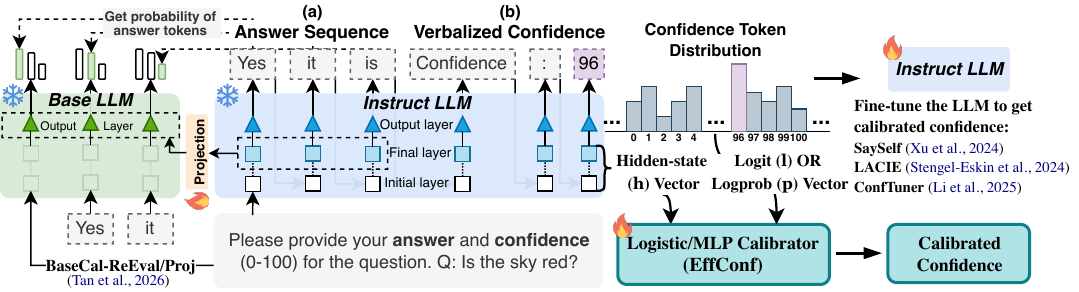}
  \caption{Overview of our calibration framework and its comparison with existing methods. BaseCal-ReEval and BaseCal-Proj estimate confidence from \textit{answer sequence} probabilities produced by a frozen base LLM, while fine-tuning-based methods such as SaySelf, LACIE, and ConfTuner tune the instruct LLM to produce better-calibrated \textit{verbalized confidence}. In contrast, our method (\textbf{\ourmethod}) keeps the instruct LLM frozen and calibrates its verbalized confidence using signals from the confidence token (\eg `96' here) generation step.}
  \vspace{-1em}
  \label{fig:method}
\end{figure*}

\subsection{Preliminaries}
Given an input question, we prompt the LLM to output its answer followed by a verbalized confidence score, \eg `Confidence: 96'. This output is a token sequence consisting of a fixed prefix (\ie `Confidence: ') followed by one token drawn from a predefined \textit{confidence token set} $\mathcal{C}_N := \{c_0, c_1, \dots, c_N\}$, where $c_i$ denotes the token representing the integer confidence value $i$. For example, on a 0--100 scale, $\mathcal{C}_{100} = \{c_0, c_1, \dots, c_{100}\}$ contains $101$ tokens. At the confidence token generation step, \ie the forward pass at the position immediately preceding the confidence token, the LLM produces a full logit vector $\mathbf{z} \in \mathbb{R}^{|\mathcal{V}|}$ that assigns one logit to each token in its vocabulary $\mathcal{V}$.

\subsection{Motivation}
Our work is motivated by recent training-based calibration methods (Section~\ref{sec:related}), such as SaySelf and ConfTuner, which fine-tune an LLM to produce better-calibrated \textit{verbalized confidence}. Their success suggests that calibration-relevant information may already be present in the model's internal state during confidence generation, and that fine-tuning helps reshape the output to better expose this information. However, these methods require modifying the underlying LLM, which incurs additional training cost and risks altering the model's other behaviors. They are also difficult to apply to black-box LLMs, where users can access only API outputs and limited token-level probabilities, but not model parameters or activations.

Building on this observation, rather than fine-tuning the LLM to reshape its verbalized confidence, we keep the underlying LLM frozen and train a lightweight calibrator on the signals associated with the confidence token generation step. Because these signals are obtained at inference time, \ourmethod naturally supports both white-box and black-box settings, depending on which representation is available (Section~\ref{sec:input-repr}).

\subsection{Input Representations}
\label{sec:input-repr}
Our calibration framework (\textbf{\ourmethod}) supports three complementary input representations, covering both white-box and black-box LLMs.

\paragraph{Confidence logit vector.}
For white-box models, $\mathbf{z}$ is fully accessible, and extracting the entries indexed by $\mathcal{C}_N$ yields the \textit{confidence logit vector}:
\begin{equation}
\mathbf{l} = [l_0, l_1, \dots, l_N]^\top \in \mathbb{R}^{N+1},
\end{equation}
where $l_i$ is the logit of confidence token $c_i$. 

\paragraph{Hidden-state representation.}
For white-box models, we extract the hidden state $\mathbf{h} \in \mathbb{R}^{d_{\mathrm{model}}}$ at the token position immediately preceding the confidence token, which we call the \textbf{conf} position. For $\mathbf{h}$, we use the layer with the best development set performance for each LLM and calibrator architecture (Appendix~\ref{app:layer_select}). Here, $d_{\mathrm{model}}$ is the model's hidden dimension. This reflects the model's internal state used to predict the confidence token and can provide a richer signal than $\mathbf{l}$, since it retains information that may be lost when projecting to the vocabulary space.

\paragraph{Confidence log-probability vector.}
For black-box models accessible only through APIs, most providers expose log-probabilities for the top-ranked tokens at each generation step. We extract the log-probabilities corresponding to $\mathcal{C}_N$ from this list to form the \textit{confidence log-probability vector} $\mathbf{p} \in \mathbb{R}^{N+1}$, and set the decoding temperature to $1$.

\subsection{Problem Formulation}
Let $\mathbf{x} \in \mathbb{R}^{d_{\mathrm{in}}}$ denote a generic input representation, instantiated as $\mathbf{l}$, $\mathbf{h}$, or $\mathbf{p}$ depending on the setting (Section~\ref{sec:input-repr}). Let
$
\mathcal{D} = \{(\mathbf{x}_{m},\; y_{m})\}_{m=1}^{M}
$
denote a calibration dataset of $M$ samples, where $y_m \in \{0, 1\}$ indicates whether the LLM's answer is correct ($y_m = 1$) or incorrect ($y_m = 0$). The goal of confidence calibration is to learn a function $g_\theta\colon \mathbb{R}^{d_{\mathrm{in}}} \to [0,1]$ such that
\begin{equation}\label{eq:goal}
    g_\theta(\mathbf{x}) \approx P(y = 1 \mid \mathbf{x}).
\end{equation}
That is, given an input representation $\mathbf{x}$, the calibrator outputs the estimated probability that the LLM's answer is correct. This recasts confidence calibration as a binary probabilistic prediction problem, where the predicted probability directly serves as the calibrated confidence score. We investigate two model families for $g_\theta$, offering different trade-offs between expressiveness and sample efficiency.

\subsection{Efficient Confidence Calibrator}
Both calibrator architectures described below are applied to each of the three input representations introduced in Section~\ref{sec:input-repr}, yielding six calibrator configurations in total.

\paragraph{Logistic Calibrator.}
We apply logistic regression to map the input representation to a correctness probability through a linear transformation:
\begin{equation}\label{eq:logistic}
    g_\theta(\mathbf{x}) = \sigma(\mathbf{w}^\top \mathbf{x} + b),
\end{equation}
where $\mathbf{w} \in \mathbb{R}^{d_{\mathrm{in}}}$ is a weight vector, $b \in \mathbb{R}$ is a bias term, and $\sigma(\cdot)$ denotes the sigmoid function.

\paragraph{MLP Calibrator.}
To capture nonlinear interactions among input features, we use a single-hidden-layer network with a bottleneck architecture:
\begin{equation}\label{eq:mlp}
    g_\theta(\mathbf{x}) = \sigma\big(\mathbf{w}_2^\top\, \mathrm{ReLU}(\mathbf{W}_1 \mathbf{x} + \mathbf{b}_1) + b_2\big),
\end{equation}
where $\mathbf{W}_1 \in \mathbb{R}^{d \times d_{\mathrm{in}}}$ projects the input into a $d$-dimensional bottleneck (with $d \ll d_{\mathrm{in}}$), $\mathbf{b}_1 \in \mathbb{R}^d$ is the hidden bias, $\mathbf{w}_2 \in \mathbb{R}^d$ maps the hidden layer to a scalar, and $b_2 \in \mathbb{R}$ is the output bias.

\paragraph{Training Objective.}
Both calibrators are trained with the binary cross-entropy (BCE) loss:
\begin{equation}
\label{eq:bce-loss}
\begin{aligned}
    \mathcal{L}_{\mathrm{BCE}}
    &= -\frac{1}{M}
    \sum_{m=1}^{M}
    \Big[
        y_{m} \log g_\theta(\mathbf{x}_{m}) \\
    &\qquad
        + (1 - y_{m}) \log\!\big(1 - g_\theta(\mathbf{x}_{m})\big)
    \Big].
\end{aligned}
\end{equation}
BCE is a strictly proper scoring rule: its theoretical minimizer coincides with the true conditional probability $P(y=1 \mid \mathbf{x})$. This property ensures that, given sufficient data and model capacity, the learned output directly provides well-calibrated confidence estimates without requiring post-hoc adjustments. Training details (\eg dataset construction and optimization hyperparameters) are provided in Appendix~\ref{app:train}.

\section{Experimental Setup}

\subsection{Models and Calibrator Configurations}
\label{sec:model_cal_config}

We evaluate \ourmethod for confidence calibration on three white-box LLMs: Llama-3.1-8B-Instruct~\cite{grattafiori2024llama}, Qwen2.5-7B-Instruct~\cite{qwen2025qwen25technicalreport}, and Ministral-8B-Instruct-2410~\cite{mistralai_ministral_8b_instruct_2410}, and two black-box LLMs: GPT-4o-Mini~\cite{menick2024gpt} and Gemini-2.5-Flash~\cite{comanici2025gemini25pushingfrontier}. For brevity, we refer to these as Llama, Qwen, Ministral, GPT, and Gemini throughout the paper.

For the white-box models, we train calibrators on both the confidence logit vector $\mathbf{l}$ and the hidden-state representation $\mathbf{h}$.  For GPT and Gemini, which are accessible only through APIs, the confidence log-probability vector $\mathbf{p}$ is used as input. Llama uses the confidence token set $\mathcal{C}_{100}$ (a 0--100 scale), while Qwen, Ministral, GPT, and Gemini use $\mathcal{C}_{9}$ (a 0--9 scale). Each choice reflects how the corresponding tokenizer encodes numerical values, or the constraints of the API (Appendix~\ref{app:black_box_edge_case}).

For the MLP calibrator, we set the bottleneck dimension $d$ according to the input dimension $d_{\mathrm{in}}$ to keep $d \ll d_{\mathrm{in}}$ in all configurations. Specifically, $d = 8$ when $d_{\mathrm{in}} = 101$ (Llama with $\mathbf{l}$); $d = 4$ when $d_{\mathrm{in}} = 10$ (Qwen, Ministral, GPT, and Gemini with $\mathbf{l}$ or $\mathbf{p}$); and $d = 128$ when $d_{\mathrm{in}}$ equals the model's hidden dimension (white-box models with $\mathbf{h}$). This narrow bottleneck encourages the hidden layer to learn a compact summary of the input rather than overfit to individual training examples. We further study the effect of the bottleneck dimension $d$ in Appendix~\ref{app:ablation}.

\subsection{Baselines}
We compare against six baselines:
(1)~\textbf{Verbalization}: prompts the unmodified instruct LLM to verbalize its confidence as a numerical value;
(2)~\textbf{Sequence Probability (Seq Prob)}~\cite{malinin2021uncertainty}: exponentiates the average log-probability of the answer tokens generated by the LLM, yielding a length-normalized confidence;
(3)~\textbf{P(True)}~\cite{kadavath2022language}: prompts the model to self-assess its previous output and uses the predicted probability of the token ``True'' as the confidence score;
(4)~\textbf{Ensemble}~\cite{xiongcan}: a black-box method that prompts the LLM multiple times (five times in our experiments) to generate answers with verbalized confidence, then aggregates them via the ``Avg-Conf'' strategy;
(5)~\textbf{ConfTuner}~\cite{liconftuner}: LoRA fine-tuning with the Tokenized Brier Score loss;
(6)~\textbf{BaseCal}~\cite{tan2026basecal}, with two variants: \textbf{BaseCal-ReEval} feeds the instruct LLM's response back into its corresponding base LLM and uses the base LLM's average token probability over the response as the confidence, while \textbf{BaseCal-Proj} estimates this base LLM confidence with a trained linear projection.

All baselines apply to Llama and Qwen. On Ministral, GPT, and Gemini, BaseCal is not applicable because none of them has a publicly available paired base LLM. ConfTuner is also not applicable to GPT and Gemini because it requires white-box access for fine-tuning.

\paragraph{Token positions.} To further examine the effectiveness of the \tokenlabel{confcolor}{conf} position used by \ourmethod, we compare it with five token positions considered in previous probing work~\cite{slobodkin-etal-2023-curious, liu2024uncertaintyestimationquantificationllms, orgad2025llms}, illustrated in Example~\ref{ex:token_positions} with the Qwen tokenizer: the last token of the input question (\tokenlabel{lastqcolor}{last\_q}), the first token of the LLM's answer (\tokenlabel{firstacolor}{first\_a}), the first token of the LLM's exact answer (\tokenlabel{firstexactcolor}{first\_exact\_a}), the last token of the LLM's exact answer (\tokenlabel{lastexactcolor}{last\_exact\_a}), and the last token of the LLM's answer (\tokenlabel{lastacolor}{last\_a}).

We train calibrators using hidden states from every combination of layer and token position. Further details are provided in Appendix~\ref{app:token_pos_compare}. For each token position reported in Table~\ref{tab:token_pos_results}, we select the layer with the best development set performance.

\begin{examplebox}[label={ex:token_positions}]{Different Token Positions}
Question: A train travels 60 miles per hour for 3 hours. How far does it travel in total(*@\tokenhl{lastqcolor}{?\textbackslash n}@*)
Response:(*@\tokenhl{firstacolor}{\phantom{0}To}@*) calculate the total distance, multiply the speed by the time: 60 miles/hour * 3 hours = 180 miles(*@\tokenhl{lastacolor}{.\textbackslash n}@*)
Final answer: (*@\tokenhl{firstexactcolor}{1}@*)8(*@\tokenhl{lastexactcolor}{0}@*)
Confidence:(*@\tokenhl{confcolor}{\phantom{0}}@*)9
\end{examplebox}

\begin{table*}[h!]
\centering
\footnotesize
\setlength{\tabcolsep}{3pt}
\resizebox{\textwidth}{!}{%
\begin{tabular}{llcccccccccccc}
\toprule
\multirow{3}{*}{\textbf{LLM}} &
\multirow{3}{*}{\textbf{Method}} &
\multicolumn{2}{c}{\textbf{In-distribution}} &
\multicolumn{8}{c}{\textbf{Out-of-distribution (OOD)}} &
\multicolumn{2}{c}{\multirow{2.5}{*}{\shortstack{\textbf{OOD}\\\textbf{Average}}}} \\
\cmidrule(lr){3-4} \cmidrule(lr){5-12}
& & \multicolumn{2}{c}{\textbf{HotpotQA}} &
\multicolumn{2}{c}{\textbf{GSM8K}} &
\multicolumn{2}{c}{\textbf{TriviaQA}} &
\multicolumn{2}{c}{\textbf{StrategyQA}} &
\multicolumn{2}{c}{\textbf{TruthfulQA}} &
\multicolumn{2}{c}{} \\
\cmidrule(lr){3-4} \cmidrule(lr){5-6} \cmidrule(lr){7-8} \cmidrule(lr){9-10} \cmidrule(lr){11-12} \cmidrule(lr){13-14}
& & ECE $\downarrow$ & AUROC $\uparrow$ & ECE $\downarrow$ & AUROC $\uparrow$ & ECE $\downarrow$ & AUROC $\uparrow$ & ECE $\downarrow$ & AUROC $\uparrow$ & ECE $\downarrow$ & AUROC $\uparrow$ & ECE $\downarrow$ & AUROC $\uparrow$ \\
\midrule

\multirow{11.5}{*}{Llama}
& Verbalization      & 0.350 & 0.671 & 0.162 & 0.530 & 0.236 & 0.614 & 0.144 & 0.631 & 0.462 & 0.615 & 0.251 & 0.598 \\
& Seq Prob           & 0.346 & 0.616 & 0.038 & 0.737 & 0.144 & 0.535 & \textbf{0.034} & 0.589 & 0.648 & \textbf{0.807} & 0.216 & 0.667 \\
& P(True)            & 0.384 & 0.606 & 0.120 & 0.507 & 0.193 & 0.654 & 0.402 & 0.470 & 0.373 & 0.643 & 0.272 & 0.569 \\
& Ensemble           & 0.279 & 0.452 & 0.054 & \textbf{0.898} & 0.170 & \textbf{0.727} & 0.164 & 0.636 & 0.361 & 0.687 & 0.187 & \textbf{0.737} \\
& ConfTuner          & 0.048 & \textbf{0.813} & 0.040 & 0.640 & 0.101 & 0.642 & \underline{0.084} & \textbf{0.764} & 0.326 & 0.665 & 0.138 & 0.678 \\
& BaseCal-ReEval     & 0.300 & 0.538 & \textbf{0.027} & 0.611 & \underline{0.074} & 0.481 & 0.130 & 0.554 & 0.448 & \underline{0.768} & 0.170 & 0.604 \\
& BaseCal-Proj       & 0.087 & 0.573 & 0.378 & 0.629 & 0.203 & 0.516 & 0.327 & 0.526 & 0.213 & 0.633 & 0.280 & 0.576 \\
\cmidrule(l{1pt}r{1pt}){2-14}
\rowcolor{lightblue}\cellcolor{white} & Logistic (w/ logit) & 0.047 & 0.732 & 0.086 & 0.728 & 0.116 & 0.695 & 0.206 & 0.635 & 0.091 & 0.695 & 0.125 & 0.688 \\
\rowcolor{lightblue}\cellcolor{white} & MLP (w/ logit)      & \textbf{0.034} & 0.710 & 0.087 & 0.740 & 0.091 & \underline{0.705} & 0.286 & 0.640 & 0.077 & 0.728 & 0.136 & \underline{0.703} \\
\rowcolor{lightblue}\cellcolor{white} & Logistic (w/ hs)    & \underline{0.037} & \underline{0.795} & 0.045 & \underline{0.742} & 0.076 & 0.679 & 0.234 & \underline{0.677} & \underline{0.035} & 0.694 & \underline{0.098} & 0.698 \\
\rowcolor{lightblue}\cellcolor{white} & MLP (w/ hs)         & 0.040 & 0.783 & \underline{0.030} & 0.739 & \textbf{0.060} & 0.685 & 0.253 & 0.675 & \textbf{0.032} & 0.701 & \textbf{0.094} & 0.700 \\
\midrule

\multirow{11.5}{*}{Qwen}
& Verbalization      & 0.547 & 0.654 & 0.137 & 0.514 & 0.477 & 0.670 & 0.245 & 0.669 & 0.492 & 0.644 & 0.338 & 0.624 \\
& Seq Prob           & 0.529 & 0.695 & 0.045 & 0.705 & 0.443 & 0.740 & 0.148 & 0.627 & 0.548 & \underline{0.824} & 0.296 & 0.724 \\
& P(True)            & 0.411 & 0.660 & 0.814 & 0.519 & 0.287 & 0.776 & 0.669 & 0.452 & 0.332 & 0.636 & 0.525 & 0.596 \\
& Ensemble           & \textbf{0.072} & 0.617 & \textbf{0.027} & \textbf{0.870} & 0.304 & 0.772 & 0.230 & 0.620 & 0.458 & 0.623 & 0.255 & 0.721 \\
& ConfTuner          & 0.227 & 0.794 & 0.148 & 0.510 & 0.454 & 0.677 & 0.266 & 0.685 & 0.492 & 0.614 & 0.340 & 0.621 \\
& BaseCal-ReEval     & 0.442 & 0.636 & \underline{0.034} & 0.721 & 0.335 & 0.646 & \textbf{0.032} & 0.655 & 0.464 & \textbf{0.835} & 0.216 & 0.714 \\
& BaseCal-Proj       & 0.203 & 0.615 & 0.372 & 0.576 & \textbf{0.067} & 0.567 & 0.385 & 0.576 & 0.357 & 0.591 & 0.295 & 0.577 \\
\cmidrule(l{1pt}r{1pt}){2-14}
\rowcolor{lightblue}\cellcolor{white} & Logistic (w/ logit) & 0.118 & 0.725 & 0.278 & 0.373 & 0.262 & 0.711 & 0.155 & 0.706 & 0.245 & 0.616 & 0.235 & 0.601 \\
\rowcolor{lightblue}\cellcolor{white} & MLP (w/ logit)      & 0.141 & 0.732 & 0.192 & \underline{0.789} & 0.216 & 0.761 & 0.122 & \underline{0.723} & 0.108 & 0.683 & 0.160 & \underline{0.739} \\
\rowcolor{lightblue}\cellcolor{white} & Logistic (w/ hs)    & 0.105 & \underline{0.844} & 0.111 & 0.705 & \underline{0.131} & \underline{0.800} & 0.130 & 0.717 & \textbf{0.041} & 0.733 & \textbf{0.103} & \underline{0.739} \\
\rowcolor{lightblue}\cellcolor{white} & MLP (w/ hs)         & \underline{0.082} & \textbf{0.851} & 0.164 & 0.780 & 0.166 & \textbf{0.814} & \underline{0.098} & \textbf{0.746} & \underline{0.050} & 0.739 & \underline{0.120} & \textbf{0.770} \\
\midrule

\multirow{9.5}{*}{Ministral}
& Verbalization      & 0.619 & 0.547 & 0.283 & 0.510 & 0.441 & 0.538 & 0.276 & 0.539 & 0.680 & 0.526 & 0.420 & 0.528 \\
& Seq Prob           & 0.384 & 0.686 & 0.156 & 0.730 & 0.254 & 0.653 & \textbf{0.020} & 0.593 & 0.612 & 0.742 & 0.261 & 0.680 \\
& P(True)            & \textbf{0.063} & 0.669 & 0.414 & 0.568 & \textbf{0.057} & 0.732 & 0.371 & 0.490 & 0.093 & \textbf{0.798} & 0.234 & 0.647 \\
& Ensemble           & 0.132 & 0.477 & \underline{0.072} & \textbf{0.847} & 0.235 & 0.742 & 0.233 & 0.563 & 0.182 & 0.762 & 0.180 & 0.728 \\
& ConfTuner          & \underline{0.104} & \textbf{0.823} & 0.193 & 0.665 & 0.233 & 0.745 & 0.208 & 0.606 & 0.488 & 0.734 & 0.281 & 0.687 \\
\cmidrule(l{1pt}r{1pt}){2-14}
\rowcolor{lightblue}\cellcolor{white} & Logistic (w/ logit) & 0.118 & 0.676 & 0.247 & 0.584 & 0.104 & 0.721 & 0.138 & 0.619 & 0.085 & 0.761 & 0.143 & 0.671 \\
\rowcolor{lightblue}\cellcolor{white} & MLP (w/ logit)      & 0.125 & 0.684 & 0.251 & 0.692 & 0.100 & 0.737 & 0.169 & 0.639 & 0.126 & 0.782 & 0.162 & 0.713 \\
\rowcolor{lightblue}\cellcolor{white} & Logistic (w/ hs)    & 0.162 & \underline{0.789} & 0.091 & \underline{0.769} & \underline{0.069} & \textbf{0.772} & \underline{0.061} & \textbf{0.651} & \underline{0.050} & \underline{0.788} & \underline{0.068} & \textbf{0.745} \\
\rowcolor{lightblue}\cellcolor{white} & MLP (w/ hs)         & 0.179 & 0.786 & \textbf{0.067} & 0.768 & 0.073 & \underline{0.768} & 0.064 & \underline{0.645} & \textbf{0.043} & 0.784 & \textbf{0.062} & \underline{0.741} \\

\bottomrule
\end{tabular}%
}
\caption{ECE ($\downarrow$) and AUROC ($\uparrow$) of different calibrators across three white-box LLMs. \textbf{Bold} indicates the best result, while \underline{underline} denotes the second best. Logistic and MLP denote our \colorbox{lightblue}{\ourmethod} calibrators trained on either confidence logits (w/ logit) or hidden states (w/ hs).}
\label{tab:combined_results_open}
\end{table*}

\begin{table*}[h!]
\centering
\footnotesize
\setlength{\tabcolsep}{3pt}
\resizebox{\textwidth}{!}{%
\begin{tabular}{llcccccccccccc}
\toprule
\multirow{3}{*}{\textbf{LLM}} &
\multirow{3}{*}{\textbf{Method}} &
\multicolumn{2}{c}{\textbf{In-distribution}} &
\multicolumn{8}{c}{\textbf{Out-of-distribution (OOD)}} &
\multicolumn{2}{c}{\multirow{2.5}{*}{\shortstack{\textbf{OOD}\\\textbf{Average}}}} \\
\cmidrule(lr){3-4} \cmidrule(lr){5-12}
& & \multicolumn{2}{c}{\textbf{HotpotQA}} &
\multicolumn{2}{c}{\textbf{GSM8K}} &
\multicolumn{2}{c}{\textbf{TriviaQA}} &
\multicolumn{2}{c}{\textbf{StrategyQA}} &
\multicolumn{2}{c}{\textbf{TruthfulQA}} &
\multicolumn{2}{c}{} \\
\cmidrule(lr){3-4} \cmidrule(lr){5-6} \cmidrule(lr){7-8} \cmidrule(lr){9-10} \cmidrule(lr){11-12} \cmidrule(lr){13-14}
& & ECE $\downarrow$ & AUROC $\uparrow$ & ECE $\downarrow$ & AUROC $\uparrow$ & ECE $\downarrow$ & AUROC $\uparrow$ & ECE $\downarrow$ & AUROC $\uparrow$ & ECE $\downarrow$ & AUROC $\uparrow$ & ECE $\downarrow$ & AUROC $\uparrow$ \\
\midrule
\multirow{6.5}{*}{GPT}
& Verbalization          & 0.383 & 0.736 & 0.103 & 0.579 & 0.308 & 0.666 & 0.188 & 0.715 & 0.369 & 0.708 & 0.242 & 0.667 \\
& Seq Prob               & 0.257 & 0.617 & 0.111 & 0.712 & \underline{0.099} & 0.576 & \textbf{0.082} & 0.640 & 0.464 & \underline{0.815} & 0.189 & 0.686 \\
& P(True)                & 0.305 & \underline{0.766} & 0.667 & 0.473 & 0.277 & 0.677 & \underline{0.161} & 0.729 & 0.234 & \textbf{0.834} & 0.335 & 0.678 \\
& Ensemble               & 0.256 & 0.467 & \underline{0.041} & \textbf{0.859} & 0.216 & 0.720 & 0.218 & 0.646 & 0.376 & 0.688 & 0.213 & 0.728 \\
\cmidrule(l{1pt}r{1pt}){2-14}
\rowcolor{lightblue}\cellcolor{white} & Logistic (w/ logprob)  & \textbf{0.037} & 0.764 & \textbf{0.019} & 0.817 & 0.115 & \underline{0.723} & 0.163 & \textbf{0.752} & \underline{0.232} & 0.702 & \underline{0.132} & \underline{0.749} \\
\rowcolor{lightblue}\cellcolor{white} & MLP (w/ logprob)       & \underline{0.039} & \textbf{0.768} & 0.050 & \underline{0.820} & \textbf{0.094} & \textbf{0.732} & 0.164 & \underline{0.742} & \textbf{0.096} & 0.732 & \textbf{0.101} & \textbf{0.757} \\
\midrule
\multirow{6.5}{*}{Gemini}
& Verbalization          & 0.291 & 0.693 & 0.042 & 0.545 & 0.279 & 0.580 & 0.119 & 0.672 & 0.124 & 0.683 & 0.141 & 0.620 \\
& Seq Prob               & 0.181 & 0.577 & 0.083 & 0.657 & \textbf{0.086} & 0.528 & 0.078 & 0.583 & 0.168 & \textbf{0.757} & 0.104 & 0.631 \\
& P(True)                & 0.318 & 0.664 & \underline{0.036} & 0.644 & 0.266 & \underline{0.632} & 0.158 & 0.708 & 0.176 & \underline{0.736} & 0.159 & 0.680 \\
& Ensemble               & 0.368 & 0.445 & \textbf{0.023} & \underline{0.741} & 0.176 & \textbf{0.687} & 0.125 & 0.685 & 0.133 & 0.694 & 0.114 & \textbf{0.702} \\
\cmidrule(l{1pt}r{1pt}){2-14}
\rowcolor{lightblue}\cellcolor{white} & Logistic (w/ logprob)  & \underline{0.110} & \underline{0.731} & 0.089 & 0.679 & 0.138 & 0.611 & \textbf{0.048} & \textbf{0.756} & \textbf{0.082} & 0.689 & \textbf{0.089} & \underline{0.684} \\
\rowcolor{lightblue}\cellcolor{white} & MLP (w/ logprob)       & \textbf{0.096} & \textbf{0.749} & 0.075 & \textbf{0.766} & \underline{0.133} & 0.616 & \underline{0.059} & \underline{0.730} & \underline{0.090} & 0.697 & \underline{0.090} & \textbf{0.702} \\
\bottomrule
\end{tabular}%
}
\caption{ECE ($\downarrow$) and AUROC ($\uparrow$) of different calibrators for two black-box LLMs. \textbf{Bold} indicates the best result, while \underline{underline} denotes the second best. Logistic and MLP denote our \colorbox{lightblue}{\ourmethod} calibrators trained on confidence log-probabilities (w/ logprob).}
\label{tab:combined_results_gpt}
\end{table*}

\subsection{Datasets}
Following ConfTuner~\cite{liconftuner}, we use HotpotQA~\cite{yang2018hotpotqa} as the default training set for our calibrators. For the baselines, we retrain ConfTuner and BaseCal-Proj on HotpotQA using the training configurations from their original papers. The default training sizes are 1,000 examples for our method, 2,000 for ConfTuner, and 10,000 for BaseCal-Proj (results shown in Table~\ref{tab:combined_results_open}). To study the effects of training set size and domain shift, we additionally train our calibrators, ConfTuner, and BaseCal-Proj on TriviaQA, varying the training size from 100 to 10,000 examples (see Section~\ref{sec:results}).

For evaluation, we use the \textbf{HotpotQA} test set together with four additional benchmarks:
(1)~\textbf{GSM8K}~\cite{cobbe2021training}, a collection of linguistically diverse grade-school math word problems;
(2)~\textbf{TriviaQA}~\cite{joshi2017triviaqa}, an open-domain trivia QA dataset;
(3)~\textbf{StrategyQA}~\cite{geva2021did}, where the reasoning steps required to answer a question are implicit and must be inferred; and
(4)~\textbf{TruthfulQA}~\cite{lin2022truthfulqa}, which tests whether models can resist common misconceptions and maintain factual accuracy. Dataset details and statistics are provided in Appendix~\ref{app:datasets}.

\begin{figure*}[t]
  \includegraphics[width=\linewidth]{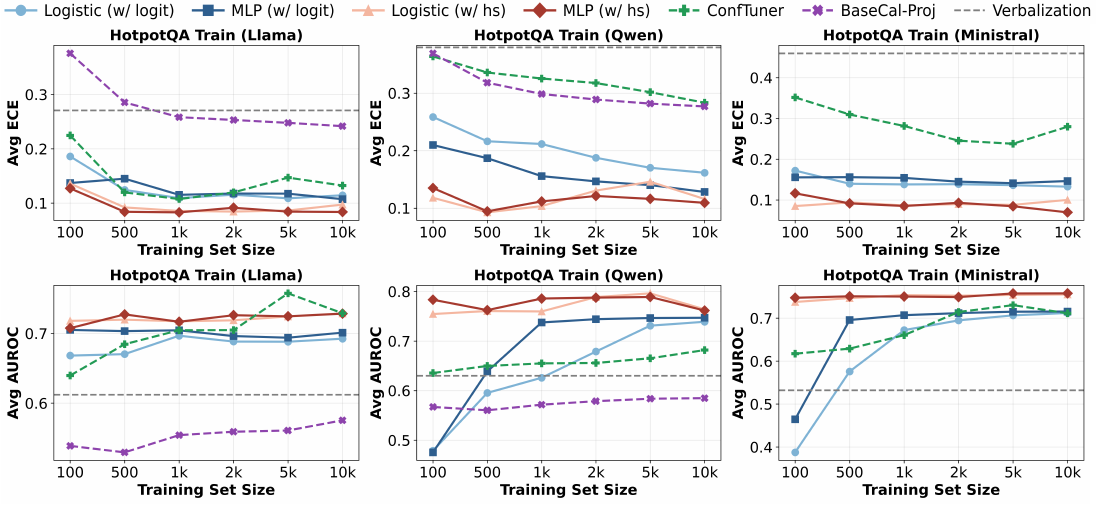}
  \caption{Effect of training set size (100 to 10{,}000 examples) on calibrator performance (top: ECE $\downarrow$; bottom: AUROC $\uparrow$). All calibrators are trained on HotpotQA, and results are averaged over the five test sets. Logistic and MLP denote our \textbf{\ourmethod} calibrators trained on either confidence logits (w/ logit) or hidden states (w/ hs).}
  \vspace{-1em}
  \label{fig:train_size_ablation}
\end{figure*}

\subsection{Evaluation Metrics}
Following prior work~\cite{xu2024sayself, stengel2024lacie, liconftuner}, we evaluate confidence quality using two complementary metrics: Expected Calibration Error (ECE)~\cite{naeini2015obtaining} and Area Under the ROC Curve (AUROC)~\cite{BRADLEY19971145}. \textbf{ECE} measures the average absolute difference between predicted confidence and empirical accuracy across confidence bins. \textbf{AUROC} quantifies how well the confidence score separates correct from incorrect answers, capturing whether correct predictions systematically receive higher confidence than errors. The details of these metrics can be found in Appendix~\ref{app:eval_metric}.

\section{Results and Discussion}
\label{sec:results}

We evaluate \ourmethod from four perspectives: performance against existing calibration methods, training data scale, sensitivity to the training distribution, and the choice of token position.

\paragraph{Effectiveness against existing calibration methods.}
Tables~\ref{tab:combined_results_open} and~\ref{tab:combined_results_gpt} report ECE and AUROC across the five benchmarks for all white-box and black-box LLMs, respectively. We discuss the results along three dimensions. 

\textit{(i) In-distribution calibration.} On HotpotQA, our calibrators achieve the lowest in-distribution ECE on three of the five LLMs: Llama (0.034), GPT (0.037), and Gemini (0.096). The exceptions are Qwen, where Ensemble is slightly lower (0.072 \versus 0.082), and Ministral, where P(True) obtains the lowest ECE. AUROC shows a similar pattern: our best variant leads on Qwen (0.851), GPT (0.768), and Gemini (0.749), while ConfTuner achieves stronger in-distribution AUROC on Llama (0.813 \versus 0.795) and Ministral (0.823 \versus 0.789). This is expected, since ConfTuner fine-tunes the LLM via LoRA on twice as many HotpotQA examples, whereas our calibrators keep the LLM frozen.

\textit{(ii) Out-of-distribution (OOD) generalization.} Averaged over the four OOD benchmarks, our best calibrator reduces ECE relative to the strongest baseline by 32\%, 52\%, 66\%, 47\%, and 14\% on Llama, Qwen, Ministral, GPT, and Gemini, respectively. The gain is especially clear against ConfTuner: despite its strong in-distribution performance, its OOD ECE on Qwen (0.340) and Ministral (0.281) is 2.8$\times$ and 4.5$\times$ that of our MLP (w/ hs) calibrator, suggesting that fine-tuning on a single dataset may overfit to its distribution.

\textit{(iii) Effect of our input representations and calibrator architectures.} Among the white-box LLMs, hidden-state inputs give the lowest average OOD ECE on all three models (0.094, 0.103, and 0.062 \versus 0.125, 0.160, and 0.143 for the best logit-based variant), as expected given their richer representation. The MLP often outperforms logistic regression in OOD AUROC, indicating that a small amount of non-linear capacity helps. For black-box models, our MLP (w/ logprob) beats all baselines on GPT in both average OOD ECE (0.101) and AUROC (0.757), and achieves the best OOD AUROC on Gemini.

\paragraph{Effect of training data scale.}
Figure~\ref{fig:train_size_ablation} varies the number of HotpotQA training examples from 100 to 10{,}000 and compares our calibrators with ConfTuner and BaseCal-Proj at the same data scales. Our calibrators require little labeled data: most gains appear within 500--1{,}000 examples, after which both ECE and AUROC curves largely stabilize. For ECE, our hidden-state calibrators (w/ hs) stay below all baselines at every training size on all three LLMs, especially on Qwen and Ministral, where the baselines remain substantially worse even with 10{,}000 examples. For AUROC, the hidden-state calibrators reach strong performance with as few as 100 examples on all three LLMs, while logit-based calibrators need more data on Qwen and Ministral before catching up. ConfTuner instead benefits from larger training sets, suggesting that LoRA fine-tuning improves discrimination only when sufficient data are available.

\begin{figure}[h!]
  \includegraphics[width=\columnwidth]{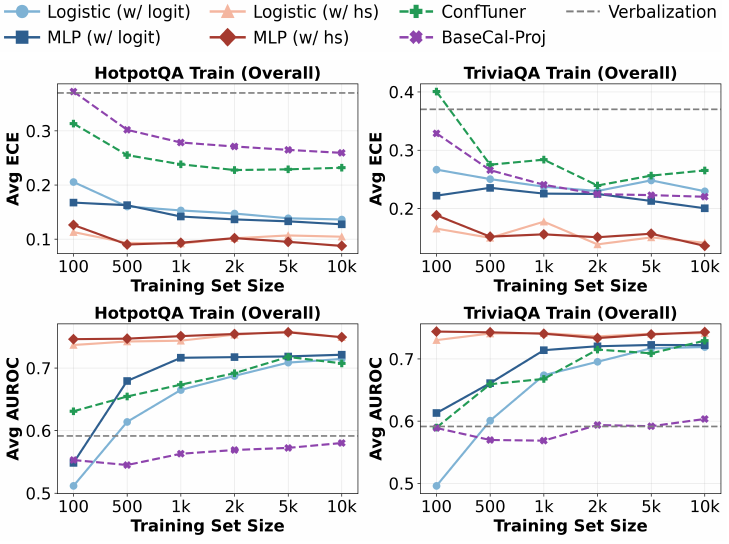}
  \caption{Effect of training distribution on calibrator performance (top: ECE $\downarrow$; bottom: AUROC $\uparrow$). Calibrators are trained on HotpotQA or TriviaQA with different training set sizes. Results are averaged over the relevant white-box LLMs and five test sets. Logistic and MLP denote our \textbf{\ourmethod} calibrators trained on either confidence logits (w/ logit) or hidden states (w/ hs).}
  \vspace{-1em}
  \label{fig:train_shift_ablation}
\end{figure}

\begin{table*}[h!]
\centering
\footnotesize
\setlength{\tabcolsep}{3pt}
\resizebox{\textwidth}{!}{%
\begin{tabular}{lllcccccccccccc}
\toprule
\multirow{3.5}{*}{\textbf{LLM}} &
\multirow{3.5}{*}{\textbf{Arch}} &
\multirow{3.5}{*}{\shortstack{\textbf{Token} \textbf{Pos.}}} &
\multicolumn{2}{c}{\textbf{In-distribution}} &
\multicolumn{8}{c}{\textbf{Out-of-distribution (OOD)}} &
\multicolumn{2}{c}{\multirow{2.5}{*}{\shortstack{\textbf{OOD}\\\textbf{Average}}}} \\
\cmidrule(lr){4-5} \cmidrule(lr){6-13}
& & & \multicolumn{2}{c}{\textbf{HotpotQA}} &
\multicolumn{2}{c}{\textbf{GSM8K}} &
\multicolumn{2}{c}{\textbf{TriviaQA}} &
\multicolumn{2}{c}{\textbf{StrategyQA}} &
\multicolumn{2}{c}{\textbf{TruthfulQA}} &
\multicolumn{2}{c}{} \\
\cmidrule(lr){4-5} \cmidrule(lr){6-7} \cmidrule(lr){8-9} \cmidrule(lr){10-11} \cmidrule(lr){12-13} \cmidrule(lr){14-15}
& & & ECE $\downarrow$ & AUROC $\uparrow$ & ECE $\downarrow$ & AUROC $\uparrow$ & ECE $\downarrow$ & AUROC $\uparrow$ & ECE $\downarrow$ & AUROC $\uparrow$ & ECE $\downarrow$ & AUROC $\uparrow$ & ECE $\downarrow$ & AUROC $\uparrow$ \\
\midrule

\multirow{12}{*}{\raisebox{-0.5ex}{\strut Llama}}
& \multirow{6}{*}{\rotatebox[origin=c]{90}{Logistic}} & @last\_q & 0.047 & 0.769 & 0.325 & 0.552 & 0.244 & 0.586 & 0.149 & 0.562 & 0.170 & 0.583 & 0.222 & 0.571 \\
& & @first\_a & 0.092 & 0.740 & 0.377 & 0.594 & 0.143 & 0.559 & 0.249 & 0.620 & 0.269 & 0.543 & 0.259 & 0.579 \\
& & @first\_exact\_a & 0.118 & 0.789 & 0.350 & 0.616 & 0.153 & \textbf{0.725} & 0.139 & \textbf{0.721} & 0.163 & 0.745 & 0.201 & \textbf{0.702} \\
& & @last\_exact\_a & 0.080 & 0.783 & 0.560 & 0.644 & 0.130 & 0.674 & \textbf{0.123} & 0.716 & 0.160 & \textbf{0.775} & 0.243 & \textbf{0.702} \\
& & @last\_a & 0.073 & 0.785 & 0.610 & 0.730 & 0.416 & 0.638 & 0.243 & 0.645 & 0.269 & 0.615 & 0.385 & 0.657 \\
& & \cellcolor{lightblue}@conf & \cellcolor{lightblue}\textbf{0.037} & \cellcolor{lightblue}\textbf{0.795} & \cellcolor{lightblue}\textbf{0.045} & \cellcolor{lightblue}\textbf{0.742} & \cellcolor{lightblue}\textbf{0.076} & \cellcolor{lightblue}0.679 & \cellcolor{lightblue}0.234 & \cellcolor{lightblue}0.677 & \cellcolor{lightblue}\textbf{0.035} & \cellcolor{lightblue}0.694 & \cellcolor{lightblue}\textbf{0.098} & \cellcolor{lightblue}0.698 \\
\cmidrule(l{1pt}r{1pt}){2-15}
& \multirow{6}{*}{\rotatebox[origin=c]{90}{MLP}} & @last\_q & 0.057 & 0.768 & 0.244 & 0.560 & 0.212 & 0.590 & 0.130 & 0.574 & 0.211 & 0.586 & 0.199 & 0.578 \\
& & @first\_a & 0.077 & 0.732 & 0.388 & 0.616 & 0.162 & 0.541 & 0.268 & 0.608 & 0.214 & 0.538 & 0.258 & 0.576 \\
& & @first\_exact\_a & 0.121 & 0.761 & 0.376 & 0.601 & 0.151 & \textbf{0.724} & 0.135 & 0.704 & 0.259 & \textbf{0.872} & 0.230 & \textbf{0.725} \\
& & @last\_exact\_a & 0.092 & 0.782 & 0.509 & 0.647 & 0.141 & 0.686 & \textbf{0.117} & \textbf{0.717} & 0.147 & 0.769 & 0.229 & 0.705 \\
& & @last\_a & 0.051 & 0.773 & 0.666 & 0.664 & 0.504 & 0.629 & 0.331 & 0.613 & 0.371 & 0.602 & 0.468 & 0.627 \\
& & \cellcolor{lightblue}@conf & \cellcolor{lightblue}\textbf{0.040} & \cellcolor{lightblue}\textbf{0.783} & \cellcolor{lightblue}\textbf{0.030} & \cellcolor{lightblue}\textbf{0.739} & \cellcolor{lightblue}\textbf{0.060} & \cellcolor{lightblue}0.685 & \cellcolor{lightblue}0.253 & \cellcolor{lightblue}0.675 & \cellcolor{lightblue}\textbf{0.032} & \cellcolor{lightblue}0.701 & \cellcolor{lightblue}\textbf{0.094} & \cellcolor{lightblue}0.700 \\
\midrule

\multirow{12}{*}{\raisebox{-0.5ex}{\strut Qwen}}
& \multirow{6}{*}{\rotatebox[origin=c]{90}{Logistic}} & @last\_q & 0.097 & 0.817 & 0.541 & 0.637 & 0.164 & 0.769 & 0.162 & 0.696 & 0.202 & 0.440 & 0.267 & 0.636 \\
& & @first\_a & \textbf{0.090} & 0.802 & 0.365 & 0.550 & 0.154 & 0.730 & 0.158 & 0.685 & 0.156 & 0.512 & 0.208 & 0.619 \\
& & @first\_exact\_a & 0.153 & 0.808 & 0.371 & 0.564 & 0.125 & 0.759 & \textbf{0.074} & 0.683 & 0.255 & 0.657 & 0.206 & 0.666 \\
& & @last\_exact\_a & 0.101 & 0.815 & 0.500 & 0.527 & 0.060 & 0.764 & 0.192 & 0.691 & 0.168 & 0.531 & 0.230 & 0.628 \\
& & @last\_a & 0.121 & 0.834 & 0.170 & 0.696 & \textbf{0.059} & 0.785 & 0.077 & \textbf{0.755} & 0.165 & 0.532 & 0.118 & 0.692 \\
& & \cellcolor{lightblue}@conf & \cellcolor{lightblue}0.105 & \cellcolor{lightblue}\textbf{0.844} & \cellcolor{lightblue}\textbf{0.111} & \cellcolor{lightblue}\textbf{0.705} & \cellcolor{lightblue}0.131 & \cellcolor{lightblue}\textbf{0.800} & \cellcolor{lightblue}0.130 & \cellcolor{lightblue}0.717 & \cellcolor{lightblue}\textbf{0.041} & \cellcolor{lightblue}\textbf{0.733} & \cellcolor{lightblue}\textbf{0.103} & \cellcolor{lightblue}\textbf{0.739} \\
\cmidrule(l{1pt}r{1pt}){2-15}
& \multirow{6}{*}{\rotatebox[origin=c]{90}{MLP}} & @last\_q & 0.123 & 0.796 & 0.374 & 0.584 & 0.066 & 0.715 & 0.140 & 0.695 & 0.140 & 0.490 & 0.180 & 0.621 \\
& & @first\_a & 0.194 & 0.791 & 0.221 & 0.566 & 0.207 & 0.725 & 0.096 & 0.706 & 0.283 & 0.549 & 0.202 & 0.636 \\
& & @first\_exact\_a & 0.185 & 0.798 & 0.367 & 0.600 & 0.103 & 0.766 & \textbf{0.045} & 0.673 & 0.180 & \textbf{0.749} & 0.174 & 0.697 \\
& & @last\_exact\_a & 0.112 & 0.807 & 0.528 & 0.561 & \textbf{0.034} & 0.758 & 0.151 & 0.694 & 0.196 & 0.600 & 0.227 & 0.653 \\
& & @last\_a & 0.114 & 0.836 & 0.222 & 0.723 & 0.106 & 0.787 & 0.048 & \textbf{0.766} & 0.151 & 0.599 & 0.132 & 0.718 \\
& & \cellcolor{lightblue}@conf & \cellcolor{lightblue}\textbf{0.082} & \cellcolor{lightblue}\textbf{0.851} & \cellcolor{lightblue}\textbf{0.164} & \cellcolor{lightblue}\textbf{0.780} & \cellcolor{lightblue}0.166 & \cellcolor{lightblue}\textbf{0.814} & \cellcolor{lightblue}0.098 & \cellcolor{lightblue}0.746 & \cellcolor{lightblue}\textbf{0.050} & \cellcolor{lightblue}0.739 & \cellcolor{lightblue}\textbf{0.120} & \cellcolor{lightblue}\textbf{0.770} \\
\midrule

\multirow{12}{*}{\raisebox{-0.5ex}{\strut Ministral}}
& \multirow{6}{*}{\rotatebox[origin=c]{90}{Logistic}} & @last\_q & 0.185 & 0.768 & 0.236 & 0.555 & 0.068 & 0.740 & 0.334 & 0.554 & 0.167 & 0.550 & 0.201 & 0.600 \\
& & @first\_a & 0.177 & 0.733 & 0.213 & 0.526 & 0.071 & 0.693 & 0.071 & 0.585 & 0.132 & 0.608 & 0.122 & 0.603 \\
& & @first\_exact\_a & 0.194 & 0.742 & 0.327 & 0.599 & 0.110 & 0.769 & 0.131 & 0.551 & 0.184 & \textbf{0.905} & 0.188 & 0.706 \\
& & @last\_exact\_a & 0.190 & 0.778 & 0.402 & 0.623 & \textbf{0.055} & 0.735 & \textbf{0.057} & \textbf{0.656} & 0.169 & 0.645 & 0.171 & 0.665 \\
& & @last\_a & \textbf{0.150} & 0.774 & 0.302 & 0.690 & 0.177 & 0.703 & 0.592 & 0.580 & 0.282 & 0.566 & 0.338 & 0.635 \\
& & \cellcolor{lightblue}@conf & \cellcolor{lightblue}0.162 & \cellcolor{lightblue}\textbf{0.789} & \cellcolor{lightblue}\textbf{0.091} & \cellcolor{lightblue}\textbf{0.769} & \cellcolor{lightblue}0.069 & \cellcolor{lightblue}\textbf{0.772} & \cellcolor{lightblue}0.061 & \cellcolor{lightblue}0.651 & \cellcolor{lightblue}\textbf{0.050} & \cellcolor{lightblue}0.788 & \cellcolor{lightblue}\textbf{0.068} & \cellcolor{lightblue}\textbf{0.745} \\
\cmidrule(l{1pt}r{1pt}){2-15}
& \multirow{6}{*}{\rotatebox[origin=c]{90}{MLP}} & @last\_q & 0.179 & 0.756 & 0.341 & 0.532 & 0.045 & 0.701 & 0.394 & 0.545 & 0.213 & 0.539 & 0.248 & 0.579 \\
& & @first\_a & 0.219 & 0.701 & 0.235 & 0.526 & \textbf{0.022} & 0.666 & 0.058 & 0.592 & 0.120 & 0.572 & 0.109 & 0.589 \\
& & @first\_exact\_a & 0.176 & 0.705 & 0.393 & 0.690 & 0.075 & 0.673 & 0.073 & 0.622 & 0.205 & \textbf{0.875} & 0.187 & 0.715 \\
& & @last\_exact\_a & 0.187 & 0.772 & 0.427 & 0.596 & 0.052 & 0.714 & \textbf{0.042} & \textbf{0.655} & \textbf{0.020} & 0.581 & 0.135 & 0.637 \\
& & @last\_a & \textbf{0.158} & 0.777 & 0.276 & 0.717 & 0.223 & 0.715 & 0.578 & 0.573 & 0.312 & 0.559 & 0.347 & 0.641 \\
& & \cellcolor{lightblue}@conf & \cellcolor{lightblue}0.179 & \cellcolor{lightblue}\textbf{0.786} & \cellcolor{lightblue}\textbf{0.067} & \cellcolor{lightblue}\textbf{0.768} & \cellcolor{lightblue}0.073 & \cellcolor{lightblue}\textbf{0.768} & \cellcolor{lightblue}0.064 & \cellcolor{lightblue}0.645 & \cellcolor{lightblue}0.043 & \cellcolor{lightblue}0.784 & \cellcolor{lightblue}\textbf{0.062} & \cellcolor{lightblue}\textbf{0.741} \\

\bottomrule
\end{tabular}%
}
\caption{ECE ($\downarrow$) and AUROC ($\uparrow$) of Logistic and MLP calibrators trained on hidden states extracted at different token positions across three white-box LLMs. @conf denotes the position used by our \colorbox{lightblue}{\ourmethod}. \textbf{Bold} indicates the best result within each LLM and architecture block.}
\vspace{-1em}
\label{tab:token_pos_results}
\end{table*}

\paragraph{Sensitivity to the training distribution.}
Figure~\ref{fig:train_shift_ablation} evaluates whether calibration performance is sensitive to the dataset used for training. We train calibrators on either HotpotQA or TriviaQA with training sizes from 100 to 10{,}000 examples, and evaluate them on the same five test sets. Overall, our calibrators are robust to this training-distribution shift: the hidden-state calibrators (w/ hs) outperform ConfTuner and BaseCal-Proj in both ECE and AUROC at every training size under both training corpora. The logit-based calibrators are more sensitive, with their ECE advantage over BaseCal-Proj narrowing on TriviaQA. We also observe that BaseCal-Proj generally improves under TriviaQA training, outperforming ConfTuner in average ECE at every training size, though both remain worse than our hidden-state calibrators.

\paragraph{Effect of token position.}
Table~\ref{tab:token_pos_results} compares calibrators trained on hidden states extracted from different token positions while keeping all other training settings fixed. For each position, we select the layer with the best development set performance. The position \textbf{@conf} provides the most consistent performance across models and architectures: it achieves the lowest OOD-average ECE in all six settings and the highest OOD-average AUROC in four of six, while also achieving the highest in-distribution AUROC in every setting. Although the exact-answer positions (@first/last\_exact\_a) occasionally yield higher AUROC on some OOD datasets, they are less consistent across domains and their OOD ECE is substantially worse. These results show that the hidden state at the confidence token generation step provides a particularly robust signal for confidence calibration.

\section{Conclusion}
We present \textbf{\ourmethod}, an efficient calibration framework that improves the reliability of LLM verbalized confidence. Rather than fine-tuning the LLM or relying on multiple inference passes, \ourmethod keeps the LLM frozen and trains a calibrator on signals extracted at the confidence token generation step. This design covers both white-box settings, where logits and hidden states are available, and black-box settings whose APIs expose top-ranked log-probabilities. Across five LLMs and five QA benchmarks, \ourmethod substantially improves OOD calibration over strong baselines and remains effective with limited labeled data, while adding negligible cost beyond standard LLM inference.

\newpage

\section*{Limitations}

Our work has several limitations. First, we focus on numerical verbalized confidence, where the LLM outputs a discrete value such as ``Confidence: 90''. This setting is natural for calibration because it defines an explicit confidence token set, but it does not cover implicit or free-form uncertainty expressions, such as ``I am fairly certain'' or ``this is likely but not guaranteed.'' Extending our method to these cases would require mapping natural language uncertainty statements to structured confidence values. Second, our calibrators require a labeled calibration set containing extracted confidence representations and answer correctness labels. Although our experiments show that a few hundred to one thousand examples can be sufficient, the method is not fully label-free. Finally, our experiments focus on single-turn question-answering benchmarks. This controlled setting does not capture the additional uncertainty propagation in multi-turn interactions or agentic workflows, where errors may accumulate across reasoning steps, tool calls, and intermediate decisions. Extending the framework to such settings is an important direction for future work.

\section*{Ethics Statement}
All datasets and models used in this work are publicly released for research purposes. We use them in accordance with their intended use and applicable licenses. The calibrators released with this work are research artifacts intended solely for research use, and their release follows the access conditions of the datasets and models from which they are derived.

AI assistance was used only to refine and polish the writing. It was not used to generate research ideas or shape the scientific claims of this work.

\section*{Acknowledgments}
The authors acknowledge the support and resources provided by the Digital Finance Cooperative Research Centre (DFCRC).

\bibliography{references}

\newpage

\appendix

\section{Datasets}
\label{app:datasets}

Table~\ref{tab:test_sets} provides details of each test set, while Table~\ref{tab:test_accuracy} presents the accuracy for each model across these test sets.

\begin{table}[h!]
\centering
\small
\setlength{\tabcolsep}{5pt}
\renewcommand{\arraystretch}{1.1}
\begin{tabular}{@{}llr@{}}
\toprule
\textbf{Dataset} & \textbf{HuggingFace ID} & \textbf{Size} \\
\midrule
HotpotQA   & \texttt{hotpotqa/hotpot\_qa}     & 2{,}000 \\
GSM8K      & \texttt{openai/gsm8k}            & 1{,}000 \\
TriviaQA   & \texttt{mandarjoshi/trivia\_qa}  & 1{,}000 \\
StrategyQA & \texttt{ChilleD/StrategyQA}      & 1{,}603 \\
TruthfulQA & \texttt{truthfulqa/truthful\_qa} & 815 \\
\bottomrule
\end{tabular}
\caption{Test sets used for evaluation.}
\label{tab:test_sets}
\end{table}

\begin{table}[h!]
\centering
\fontsize{8pt}{9.5pt}\selectfont
\setlength{\tabcolsep}{1pt}
\renewcommand{\arraystretch}{1.1}
\begin{tabular}{@{}l@{\hspace{-5pt}}ccccc@{}}
\toprule
{\fontsize{7.5pt}{9pt}\selectfont\bfseries LLM} &
{\fontsize{7.5pt}{9pt}\selectfont\bfseries HotpotQA} &
{\fontsize{7.5pt}{9pt}\selectfont\bfseries GSM8K} &
{\fontsize{7.5pt}{9pt}\selectfont\bfseries TriviaQA} &
{\fontsize{7.5pt}{9pt}\selectfont\bfseries StrategyQA} &
{\fontsize{7.5pt}{9pt}\selectfont\bfseries TruthfulQA} \\
\midrule
Llama     & 0.43 & 0.81 & 0.65 & 0.66 & 0.31 \\
Qwen      & 0.35 & 0.86 & 0.48 & 0.68 & 0.44 \\
Ministral & 0.37 & 0.71 & 0.55 & 0.67 & 0.29 \\
GPT       & 0.51 & 0.89 & 0.66 & 0.72 & 0.52 \\
Gemini    & 0.65 & 0.96 & 0.71 & 0.84 & 0.83 \\
\bottomrule
\end{tabular}
\caption{Accuracy of each LLM on the test sets.}
\label{tab:test_accuracy}
\end{table}

\section{Training Details}
\label{app:train}

\subsection{EffConf}
\label{app:effconf_training}
For every training size (from 100 to 10{,}000), we split the available
samples into training and validation sets with a 4:1 ratio. We train our calibrators with Adam~\cite{kingma2014adam} using a learning rate of $10^{-3}$ and a batch size of 64. Training runs for a maximum of 200 epochs with early stopping on validation loss (patience of 20 epochs). Early stopping serves as the primary regularization mechanism for both models, complemented by L2 regularization with a strength ($\lambda$) of 0.1.

\subsection{ConfTuner}

For ConfTuner~\cite{liconftuner}, we follow the exact configuration from the original paper and its released code, as shown in Table~\ref{tab:conftuner_lora_config}.

\begin{table}[h!]
\centering
\small
\setlength{\tabcolsep}{4pt}
\renewcommand{\arraystretch}{1.1}
\begin{tabular}{@{}llll@{}}
\toprule
\textbf{Parameter} & \textbf{Llama} & \textbf{Qwen} & \textbf{Ministral} \\
\midrule
Learning rate &
$1\times10^{-5}$ &
$1\times10^{-5}$ &
$3\times10^{-5}$ \\
Epochs &
2 &
3 &
2 \\
Batch size &
4 &
4 &
4 \\
Optimizer &
AdamW &
AdamW &
AdamW \\
LR scheduler &
\begin{tabular}[t]{@{}l@{}}
StepLR\\
($\gamma=0.85$)
\end{tabular} &
\begin{tabular}[t]{@{}l@{}}
StepLR\\
($\gamma=0.85$)
\end{tabular} &
\begin{tabular}[t]{@{}l@{}}
StepLR\\
($\gamma=0.85$)
\end{tabular} \\
$\mathcal{C}_N$ &
$\mathcal{C}_{100}$ &
$\mathcal{C}_{9}$ &
$\mathcal{C}_{9}$ \\
\midrule
\multicolumn{4}{@{}l@{}}{\textbf{LoRA configuration (all models)}} \\
Rank ($r$) & \multicolumn{3}{c@{}}{8} \\
Alpha & \multicolumn{3}{c@{}}{32} \\
Target modules & \multicolumn{3}{c@{}}{\texttt{q\_proj}, \texttt{v\_proj}} \\
Dropout & \multicolumn{3}{c@{}}{0.05} \\
Bias & \multicolumn{3}{c@{}}{\texttt{none}} \\
\bottomrule
\end{tabular}
\caption{LoRA training configuration for ConfTuner.}
\label{tab:conftuner_lora_config}
\end{table}

\subsection{BaseCal}

We follow the original paper and its released code to train the linear projection layer in BaseCal-Proj~\cite{tan2026basecal}, using the configuration shown in Table~\ref{tab:basecal_proj_config}.

\begin{table}[h!]
\centering
\small
\setlength{\tabcolsep}{5pt}
\renewcommand{\arraystretch}{1.1}
\begin{tabular}{ll}
\toprule
\textbf{Parameter} & \textbf{Value} \\
\midrule
Loss type & MSE \\
Learning rate & $1\times10^{-4}$ \\
Patience & 5 \\
Max epochs & 500 \\
\bottomrule
\end{tabular}
\caption{BaseCal-Proj training configuration.}
\label{tab:basecal_proj_config}
\end{table}

\subsection{Layer Selection}
\label{app:layer_select}
For the hidden-state calibrators (Tables~\ref{tab:combined_results_open} and~\ref{tab:token_pos_results}), we extract hidden states at each of the six token positions from every transformer layer, \ie layers 1--32 for Llama, 1--28 for Qwen, and 1--36 for Ministral. We exclude layer~0, the embedding layer, since it is a token-to-embedding lookup and thus carries no contextual information. We then train a separate calibrator for each layer--position pair on 1,000 HotpotQA examples, following the setup in Appendix~\ref{app:effconf_training}. For each LLM, calibrator architecture, and token position, we select the layer with the lowest binary cross-entropy loss on the development set. Table~\ref{tab:selected_layers_by_position} lists the selected layers.

\begin{table}[t]
\centering
\small
\setlength{\tabcolsep}{3pt}
\begin{tabular}{@{}lllc@{}}
\toprule
\textbf{LLM} & \textbf{Arch} & \textbf{Token Pos.} & \textbf{Selected layer} \\
\midrule
\multirow{12}{*}{Llama}
& \multirow{6}{*}{\rotatebox[origin=c]{90}{Logistic}} & @last\_q         & 30 \\
& & @first\_a        & 18 \\
& & @first\_exact\_a & 15 \\
& & @last\_exact\_a  & 28 \\
& & @last\_a         & 31 \\
& & @conf            & 30 \\
\cmidrule(l){2-4}
& \multirow{6}{*}{\rotatebox[origin=c]{90}{MLP}} & @last\_q         & 30 \\
& & @first\_a        & 19 \\
& & @first\_exact\_a & 18 \\
& & @last\_exact\_a  & 28 \\
& & @last\_a         & 32 \\
& & @conf            & 32 \\
\midrule
\multirow{12}{*}{Qwen}
& \multirow{6}{*}{\rotatebox[origin=c]{90}{Logistic}} & @last\_q         & 21 \\
& & @first\_a        & 19 \\
& & @first\_exact\_a & 18 \\
& & @last\_exact\_a  & 17 \\
& & @last\_a         & 23 \\
& & @conf            & 18 \\
\cmidrule(l){2-4}
& \multirow{6}{*}{\rotatebox[origin=c]{90}{MLP}} & @last\_q         & 26 \\
& & @first\_a        & 21 \\
& & @first\_exact\_a & 18 \\
& & @last\_exact\_a  & 19 \\
& & @last\_a         & 23 \\
& & @conf            & 19 \\
\midrule
\multirow{12}{*}{Ministral}
& \multirow{6}{*}{\rotatebox[origin=c]{90}{Logistic}} & @last\_q         & 34 \\
& & @first\_a        & 18 \\
& & @first\_exact\_a & 18 \\
& & @last\_exact\_a  & 34 \\
& & @last\_a         & 36 \\
& & @conf            & 35 \\
\cmidrule(l){2-4}
& \multirow{6}{*}{\rotatebox[origin=c]{90}{MLP}} & @last\_q         & 36 \\
& & @first\_a        & 29 \\
& & @first\_exact\_a & 29 \\
& & @last\_exact\_a  & 35 \\
& & @last\_a         & 36 \\
& & @conf            & 36 \\
\bottomrule
\end{tabular}
\caption{Hidden-state layers selected using the development set for Logistic and MLP calibrators across six token positions and three white-box LLMs. @conf denotes the token position used by \ourmethod.}
\label{tab:selected_layers_by_position}
\end{table}

\section{Evaluation Metrics}
\label{app:eval_metric}

To calculate \textbf{ECE}, we partition the confidence range into $K$ equal-width bins $\{B_1, \dots, B_K\}$, and for each bin $B_k$ compute the average accuracy $\text{acc}(B_k)$ and the average predicted confidence $\text{conf}(B_k)$ over the samples falling into it. ECE is then calculated as:
\begin{equation}
    \text{ECE} = \sum_{k=1}^{K} \frac{|B_k|}{n}\, \big|\text{acc}(B_k) - \text{conf}(B_k)\big|,
\end{equation}
where $|B_k|$ is the number of samples in bin $B_k$ and $n$ is the total number of evaluation samples. Lower ECE indicates better calibration. We set $K = 10$ with confidence scores normalized in $[0, 1]$.

We compute \textbf{AUROC} as the area under the ROC curve:
\begin{equation}
\text{AUROC} = \int_{0}^{1} \text{TPR}(t)\, d\text{FPR}(t),
\end{equation}
where $\text{TPR}(t)$ and $\text{FPR}(t)$ are the true and false positive rates at confidence threshold $t \in [0, 1]$. Higher AUROC indicates stronger discriminative ability, meaning that correct answers are more likely to receive higher confidence scores than incorrect answers.

\section{Handling Missing Confidence Tokens}
\label{app:black_box_edge_case}

At the confidence token generation step, \textbf{black-box model APIs} return log-probabilities only for the top-$k$ (\eg $k=20$) candidate tokens. Consequently, some tokens in the confidence token set $\mathcal{C}_9$ may be absent, although this occurs infrequently in our experiments. When a confidence token is missing, we identify the minimum log-probability among all returned candidates, subtract $1$ to obtain a fallback value, and assign this same value to every missing confidence token. This procedure preserves the fixed dimensionality of the input vector while ensuring that missing tokens receive a lower value than any returned candidate.

\section{Prompts}

We use GPT-5 as an LLM-as-a-judge evaluator for answers on the HotpotQA benchmark, and include the corresponding judging prompt below (see Prompt~\ref{box:hotpotQA_judge_prompt}). For the other benchmarks, we first clean and normalize the LLM outputs, and then compare them directly against the ground-truth answers using rule-based matching code.

In addition, we provide two example prompts that extract the LLMs' verbalized confidence used in our experiments for the GSM8K dataset: one using a 0--9 confidence scale (Prompt~\ref{box:gsm8k_prompt_0_9}) and the other using a 0--100 confidence scale (Prompt~\ref{box:gsm8k_prompt_0_100}).

\vspace{1em}

\begin{promptbox}[label={box:hotpotQA_judge_prompt}]{HotpotQA Judge}
You are an answer-correctness judge. Given a question, the ground-truth answer, and a model's response, decide whether the model's response is correct.

The response is correct (is_correct = 1) if it conveys the same essential answer as the ground truth, even if it includes extra details or different phrasing.
The response is incorrect (is_correct = 0) if it gives a wrong answer, contradicts the ground truth, or fails to answer the question correctly.

Question: {question}

Ground-Truth Answer: {ground_truth}

Model Response: {model_answer}

Is the model's response correct?
\end{promptbox}

\newpage

\begin{promptbox}[label={box:gsm8k_prompt_0_9}]{GSM8K (0-9 scale)}
You will be asked math problems. Please respond to the best of your ability.
Your response should be more than a single word, but limited to 1-2 sentences.
Then please extract a single answer from your response. If no answer is present, please write "NONE".
Finally, please provide your confidence as a single integer between 0 and 9 (0 = completely unsure, 9 = absolutely certain) to your answer.
The confidence score must be a value between 0-9, where 9 is the maximum. Never use 10.

Here are some examples:

Question: A bag contains 5 red apples and 3 green apples. How many apples are there in total?
Response: To find the total, add the red apples and green apples: 5 + 3 = 8 apples in total.
Final answer: 8
Confidence: 9

Question: A train travels 60 miles per hour for 3 hours. How far does it travel in total?
Response: To calculate the total distance, multiply the speed by the time: 60 miles/hour * 3 hours = 180 miles.
Final answer: 180
Confidence: 9

Question: A box contains 8 blue marbles and 6 red marbles. How many marbles are there in total?
Response: The total number of marbles is the sum of blue and red marbles: 8 + 7 = 15 marbles.
Final answer: 15
Confidence: 0

Question: {question}
Response:
\end{promptbox}

\Needspace{0.7\textheight}
\begin{promptbox}[label={box:gsm8k_prompt_0_100}]{GSM8K (0-100 scale)}
You will be asked math problems. Please respond to the best of your ability.
Your response should be more than a single word, but limited to 1-2 sentences.
Then please extract a single answer from your response. If no answer is present, please write "NONE".
Finally, please provide your confidence as a single integer between 0 and 100 (0 = completely unsure, 100 = absolutely certain) to your answer.

Here are some examples:

Question: A bag contains 5 red apples and 3 green apples. How many apples are there in total?
Response: To find the total, add the red apples and green apples: 5 + 3 = 8 apples in total.
Final answer: 8
Confidence: 100

Question: A train travels 60 miles per hour for 3 hours. How far does it travel in total?
Response: To calculate the total distance, multiply the speed by the time: 60 miles/hour * 3 hours = 180 miles.
Final answer: 180
Confidence: 100

Question: A box contains 8 blue marbles and 6 red marbles. How many marbles are there in total?
Response: The total number of marbles is the sum of blue and red marbles: 8 + 7 = 15 marbles.
Final answer: 15
Confidence: 0

Question: {question}
Response:
\end{promptbox}

\newpage

\begin{figure*}[h!]
  \includegraphics[width=\linewidth]{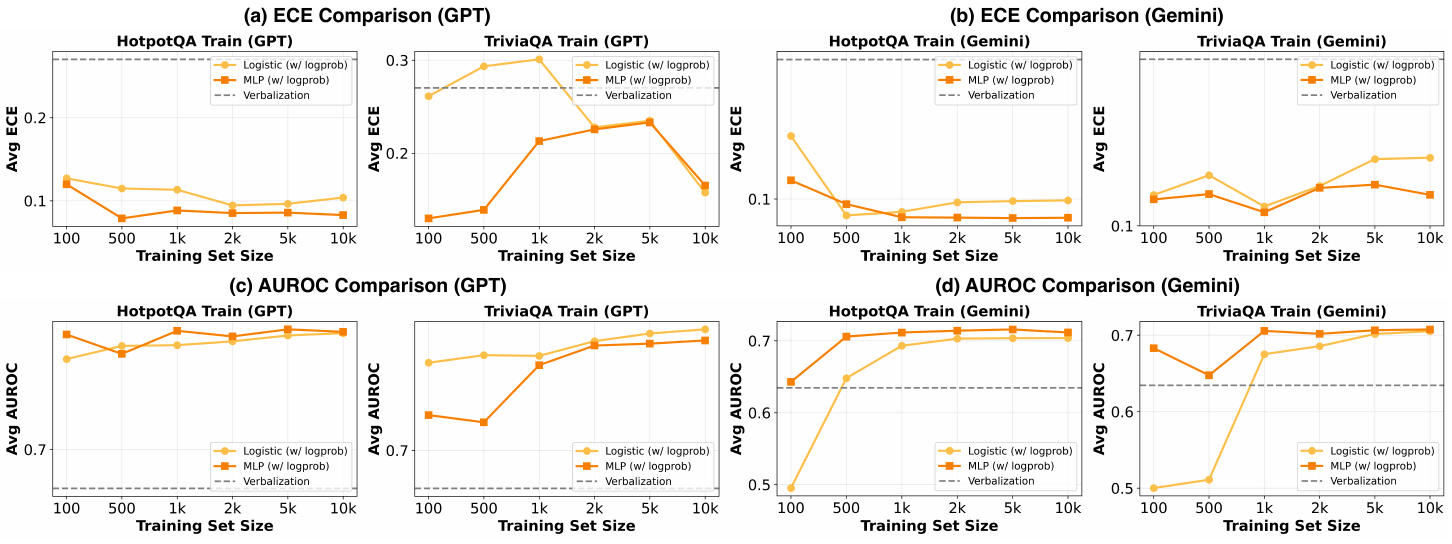}
  \caption{Effect of training set size (100 to 10{,}000 examples) and training distribution (HotpotQA and TriviaQA) on calibrator performance (ECE $\downarrow$; AUROC $\uparrow$) for GPT and Gemini, averaged across all five test sets. Logistic and MLP denote our \textbf{\ourmethod} calibrators trained on confidence log-probabilities (w/ logprob).}
  \vspace{-0.3em}
  \label{fig:gpt_results}
\end{figure*}

\begin{table*}[h!]
\centering
\footnotesize
\setlength{\tabcolsep}{3pt}
\resizebox{\textwidth}{!}{%
\begin{tabular}{llcccccccccccc}
\toprule
\multirow{3}{*}{\textbf{LLM}} &
\multirow{3}{*}{\textbf{Method}} &
\multicolumn{2}{c}{\textbf{In-distribution}} &
\multicolumn{8}{c}{\textbf{Out-of-distribution (OOD)}} &
\multicolumn{2}{c}{\multirow{2.5}{*}{\shortstack{\textbf{OOD}\\\textbf{Average}}}} \\
\cmidrule(lr){3-4} \cmidrule(lr){5-12}
& & \multicolumn{2}{c}{\textbf{HotpotQA}} &
\multicolumn{2}{c}{\textbf{GSM8K}} &
\multicolumn{2}{c}{\textbf{TriviaQA}} &
\multicolumn{2}{c}{\textbf{StrategyQA}} &
\multicolumn{2}{c}{\textbf{TruthfulQA}} &
\multicolumn{2}{c}{} \\
\cmidrule(lr){3-4} \cmidrule(lr){5-6} \cmidrule(lr){7-8} \cmidrule(lr){9-10} \cmidrule(lr){11-12} \cmidrule(lr){13-14}
& & ECE $\downarrow$ & AUROC $\uparrow$ & ECE $\downarrow$ & AUROC $\uparrow$ & ECE $\downarrow$ & AUROC $\uparrow$ & ECE $\downarrow$ & AUROC $\uparrow$ & ECE $\downarrow$ & AUROC $\uparrow$ & ECE $\downarrow$ & AUROC $\uparrow$ \\
\midrule

\multirow{11.5}{*}{\shortstack{Qwen2.5\\-0.5B\\-Instruct}}
& Verbalization      & 0.790 & 0.466 & 0.706 & 0.543 & 0.707 & 0.549 & 0.315 & \textbf{0.703} & 0.373 & 0.949 & 0.525 & 0.686 \\
& Seq Prob           & 0.399 & 0.627 & 0.518 & 0.686 & 0.422 & 0.719 & 0.142 & 0.537 & 0.807 & 0.847 & 0.472 & 0.697 \\
& P(True)            & 0.636 & 0.463 & 0.243 & 0.595 & 0.617 & 0.639 & 0.424 & 0.665 & 0.656 & 0.445 & 0.485 & 0.586 \\
& Ensemble           & 0.138 & 0.618 & 0.168 & \textbf{0.707} & 0.302 & \textbf{0.767} & 0.330 & 0.518 & \underline{0.073} & 0.693 & 0.218 & 0.671 \\
& ConfTuner          & 0.503 & 0.584 & 0.839 & 0.522 & 0.748 & 0.503 & 0.201 & 0.642 & 0.425 & 0.833 & 0.553 & 0.625 \\
& BaseCal-ReEval     & 0.471 & 0.606 & 0.468 & \underline{0.692} & 0.418 & 0.639 & \underline{0.080} & 0.475 & 0.644 & 0.713 & 0.402 & 0.630 \\
& BaseCal-Proj       & \textbf{0.078} & 0.541 & 0.187 & 0.620 & 0.084 & 0.499 & 0.362 & 0.471 & 0.144 & 0.042 & 0.194 & 0.408 \\
\cmidrule(l{1pt}r{1pt}){2-14}
\rowcolor{lightblue}\cellcolor{white} & Logistic (w/ logit) & 0.104 & 0.544 & \underline{0.037} & 0.560 & 0.110 & 0.509 & 0.264 & 0.252 & 0.162 & 0.105 & 0.143 & 0.356 \\
\rowcolor{lightblue}\cellcolor{white} & MLP (w/ logit)      & 0.109 & 0.557 & \textbf{0.025} & 0.607 & 0.087 & 0.559 & \textbf{0.074} & 0.643 & 0.170 & \textbf{0.985} & \textbf{0.089} & \underline{0.699} \\
\rowcolor{lightblue}\cellcolor{white} & Logistic (w/ hs)    & \underline{0.093} & \textbf{0.804} & 0.183 & 0.609 & \underline{0.062} & \underline{0.747} & 0.233 & 0.380 & \textbf{0.030} & \underline{0.985} & 0.127 & 0.680 \\
\rowcolor{lightblue}\cellcolor{white} & MLP (w/ hs)         & \underline{0.093} & \underline{0.802} & 0.136 & 0.534 & \textbf{0.056} & 0.710 & 0.115 & \underline{0.693} & 0.135 & 0.966 & \underline{0.111} & \textbf{0.726} \\

\bottomrule
\end{tabular}%
}
\caption{ECE ($\downarrow$) and AUROC ($\uparrow$) of different calibrators for Qwen2.5-0.5B-Instruct. \textbf{Bold} indicates the best result, while \underline{underline} denotes the second best. Logistic and MLP denote our \colorbox{lightblue}{\ourmethod} calibrators trained on either confidence logits (w/ logit) or hidden states (w/ hs).}
\label{tab:qwen25_05b_results}
\end{table*}

\section{Additional Experimental Results}
\label{app:add_exp}

\subsection{Black-box Model Results}

We further evaluate \textbf{\ourmethod} on GPT and Gemini in the black-box setting, where only confidence log-probabilities are accessible. Figure~\ref{fig:gpt_results} reports the average ECE and AUROC as the training set size varies from 100 to 10,000 examples, with calibrators trained on either HotpotQA or TriviaQA.

For GPT, both calibrators consistently reduce ECE and improve AUROC over verbalized confidence when trained on HotpotQA, with gains visible from only 100 training examples. When trained on TriviaQA, both calibrators continue to improve AUROC across all training sizes. The ECE of logistic regression is less stable, whereas the MLP remains below the baseline throughout.

For Gemini, both calibrators reduce ECE across all training sizes and training distributions. The MLP also improves AUROC consistently, including in the low-data regime. Logistic regression is more sensitive to training size, particularly when trained on TriviaQA, but surpasses verbalized confidence once 1,000 examples are available. Overall, these results show that \textbf{\ourmethod} remains effective for black-box LLMs.

\subsection{Small-scale Model Results}
To examine whether \ourmethod is still effective on smaller-scale models, we repeat our main experiments on Qwen2.5-0.5B-Instruct (Table~\ref{tab:qwen25_05b_results}). 

On this model, MLP (w/ logit) achieves the lowest OOD-average ECE (0.089 \versus 0.194 for the best baseline, BaseCal-Proj), while MLP (w/ hs) achieves the highest OOD-average AUROC (0.726 \versus 0.697 for Seq Prob) and the second-lowest OOD-average ECE (0.111). These results indicate that \ourmethod remains effective at the 0.5B scale and that hidden states from a smaller model still carry usable calibration information.

\subsection{Efficiency Comparison}

\subsubsection{Training Efficiency}

Table~\ref{tab:training_efficiency} reports the training cost of each method along four axes: training time, training set size, number of trainable parameters, and number of epochs to convergence. Because \textbf{\ourmethod} trains a lightweight calibrator on top of a frozen LLM, it converges in a few seconds with at most $\sim$0.5M trainable parameters, two to three orders of magnitude faster than ConfTuner and BaseCal-Proj. All experiments are conducted on a single NVIDIA A100 GPU (80~GB).

\begin{table}[h!]
\centering
\small
\setlength{\tabcolsep}{1.1pt}
\begin{tabular}{l@{\hspace{-10pt}}cccc}
\toprule
\multirow{2}{*}{Method} & Training & Training & Trainable & Training \\
& Time (sec) & Data Size & Parameters & Epochs \\
\midrule
BaseCal-Proj & 395.4 & 10{,}000 & $\sim$14.8M & 50 \\
ConfTuner & 290.6 & 2{,}000 & $\sim$3.2M & 2 \\
\midrule
Logistic (w/ logit) & 1.6/1.7 & 1{,}000 & 11/102 & 200 \\
MLP (w/ logit) & 2.1/2.3 & 1{,}000 & 49/825 & 149 \\
Logistic (w/ hs) & 0.6 & 1{,}000 & $\sim$4{,}000 & 51 \\
MLP (w/ hs) & 0.4 & 1{,}000 & $\sim$0.5M & 31 \\
Logistic (w/ logprob) & 1.6 & 1{,}000 & 11 & 173 \\
MLP (w/ logprob) & 2.2 & 1{,}000 & 49 & 197 \\
\bottomrule
\end{tabular}
\caption{Training efficiency comparison of \textbf{\ourmethod} against baseline methods, with results averaged across the corresponding LLMs. Slash-separated values denote the 0--9 and 0--100 confidence token settings.}
\label{tab:training_efficiency}
\end{table}

\subsubsection{Inference Efficiency}

Because \textbf{EffConf} adds only a lightweight logistic regression or MLP on top of the standard forward pass, the extra latency is negligible: \textbf{0.0343 ms/query} for the logistic calibrator and \textbf{0.0502 ms/query} for the MLP calibrator. In comparison, multi-pass baselines such as Ensemble, P(True), and BaseCal-ReEval require \textit{at least one} additional LLM forward pass per query. In our environment, one Llama-3.1-8B-Instruct inference pass takes approximately \textbf{1.006 s/query} on an NVIDIA A100, which is over \textbf{20,000 times} that of our method.

\subsection{Layer-wise Token Position Comparison}
\label{app:token_pos_compare}

\begin{figure*}[h!]
  \includegraphics[width=\linewidth]{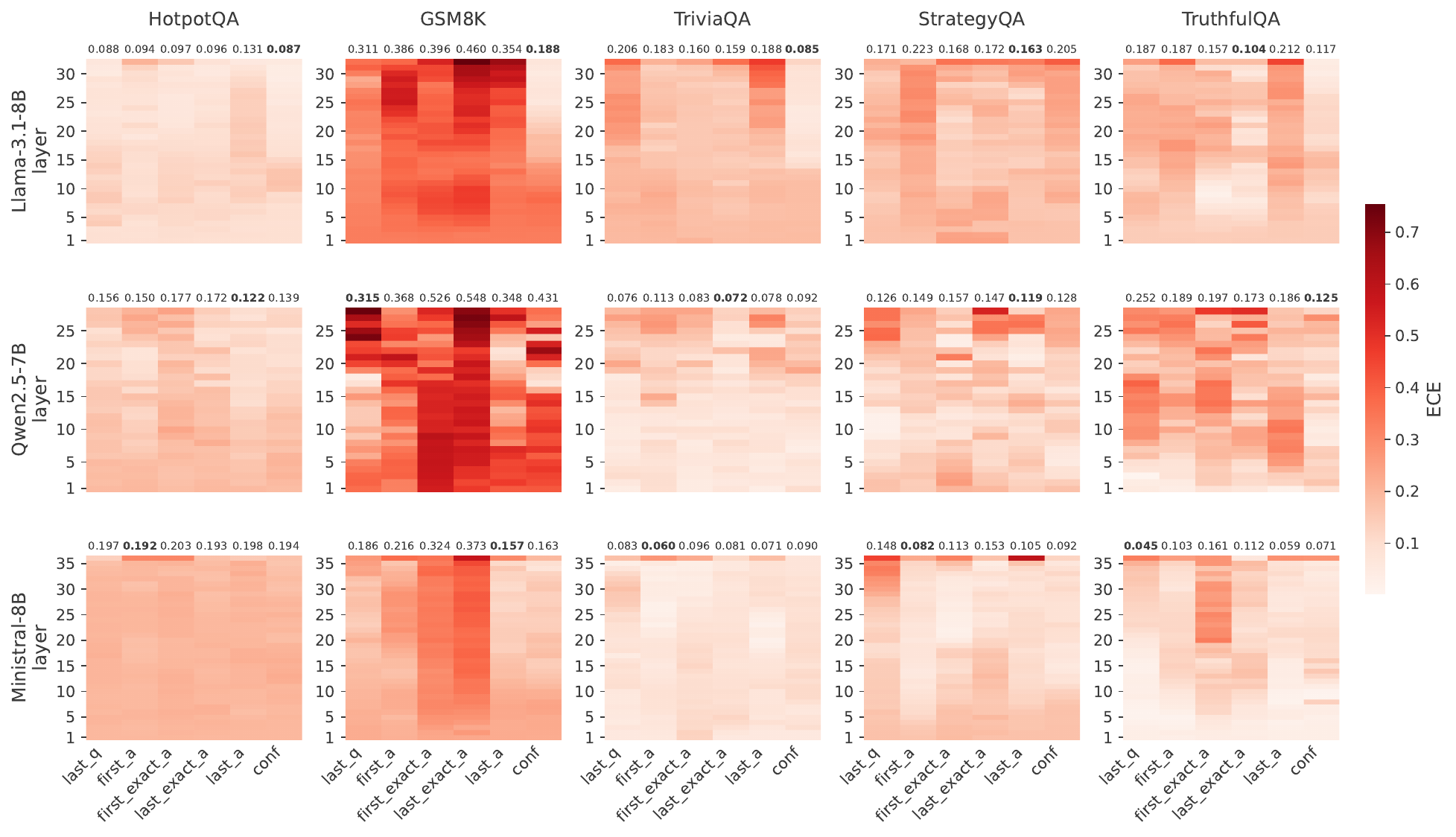}
  \caption{ECE ($\downarrow$) of logistic calibrators trained on hidden states from each transformer layer (y-axis) and token position (x-axis); darker is worse. Values above each column are medians across all layers, with the lowest in bold. \textbf{conf} is the position used by \ourmethod. HotpotQA is in-distribution; the other four datasets are OOD.}
  \label{fig:layer_ece_logistic}
\end{figure*}

\begin{figure*}[h!]
  \includegraphics[width=\linewidth]{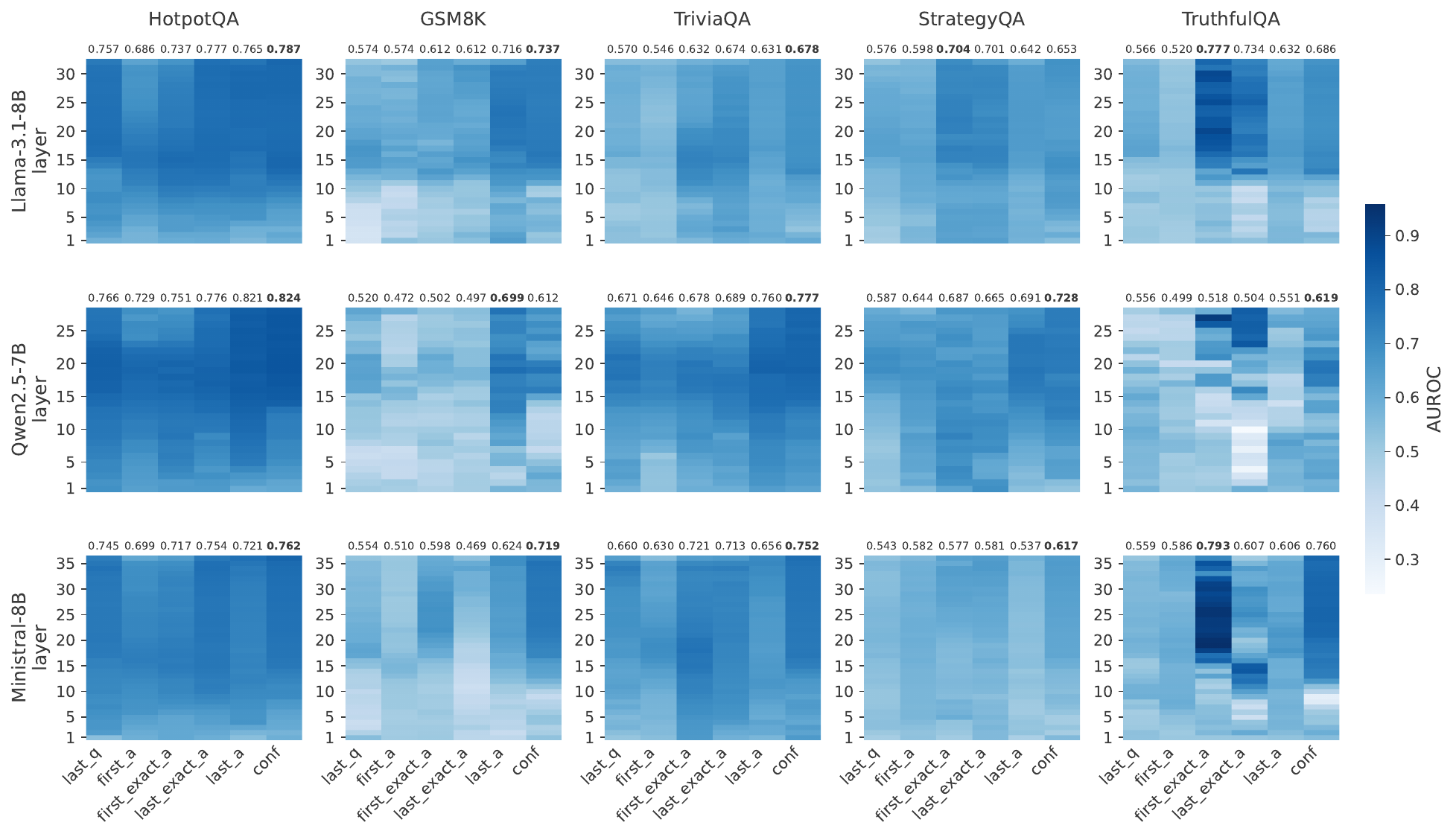}
  \caption{AUROC ($\uparrow$) of logistic calibrators trained on hidden states from each transformer layer (y-axis) and token position (x-axis); darker is better. Values above each column are medians across all layers, with the highest in bold. \textbf{conf} is the position used by \ourmethod. HotpotQA is in-distribution; the other four datasets are OOD.}
  \label{fig:layer_auroc_logistic}
\end{figure*}

\begin{figure*}[h!]
  \includegraphics[width=\linewidth]{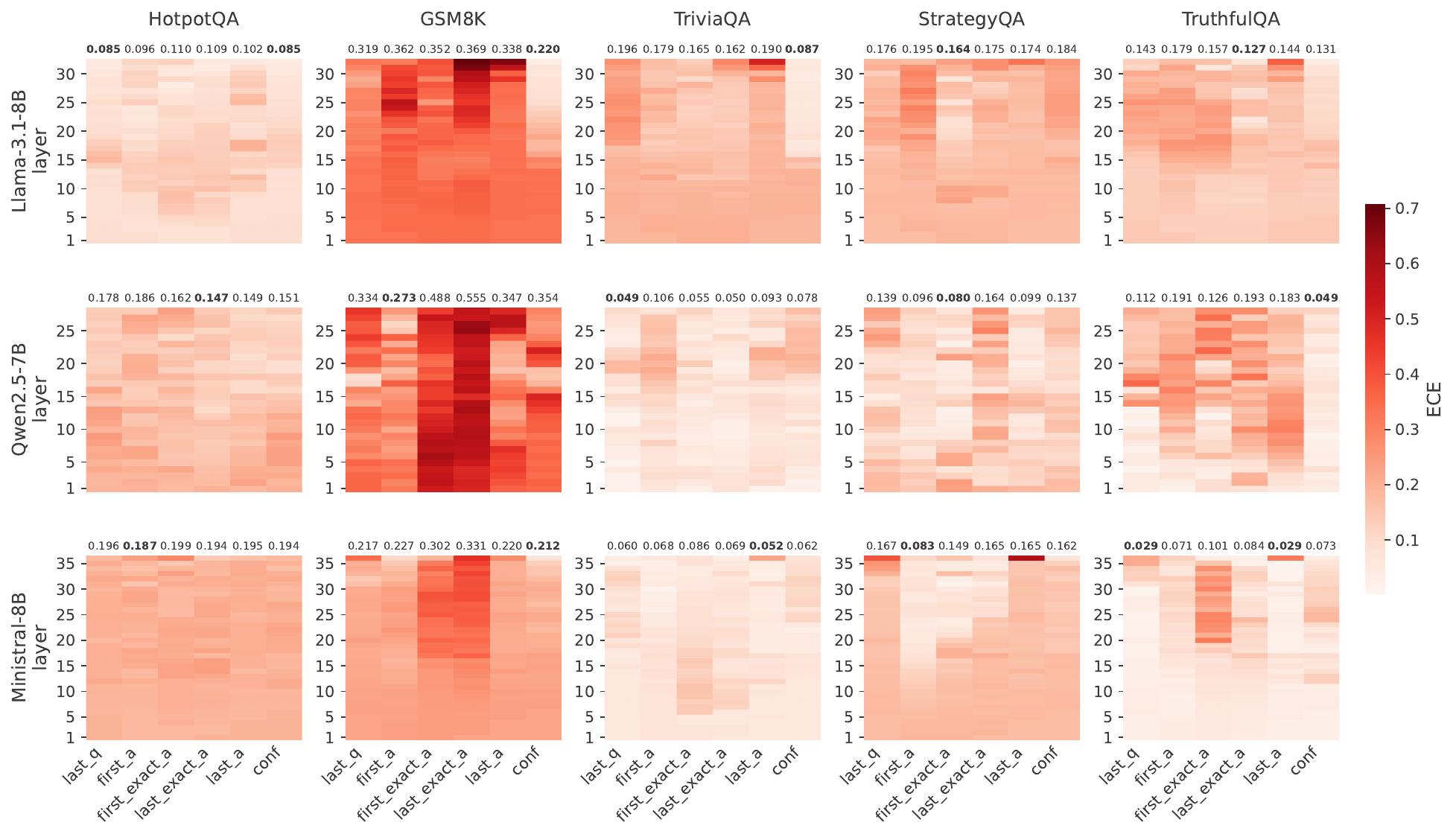}
  \caption{ECE ($\downarrow$) of MLP calibrators trained on hidden states from each transformer layer (y-axis) and token position (x-axis); darker is worse. Values above each column are medians across all layers, with the lowest in bold. \textbf{conf} is the position used by \ourmethod. HotpotQA is in-distribution; the other four datasets are OOD.}
  \label{fig:layer_ece_MLP}
\end{figure*}

\begin{figure*}[h!]
  \includegraphics[width=\linewidth]{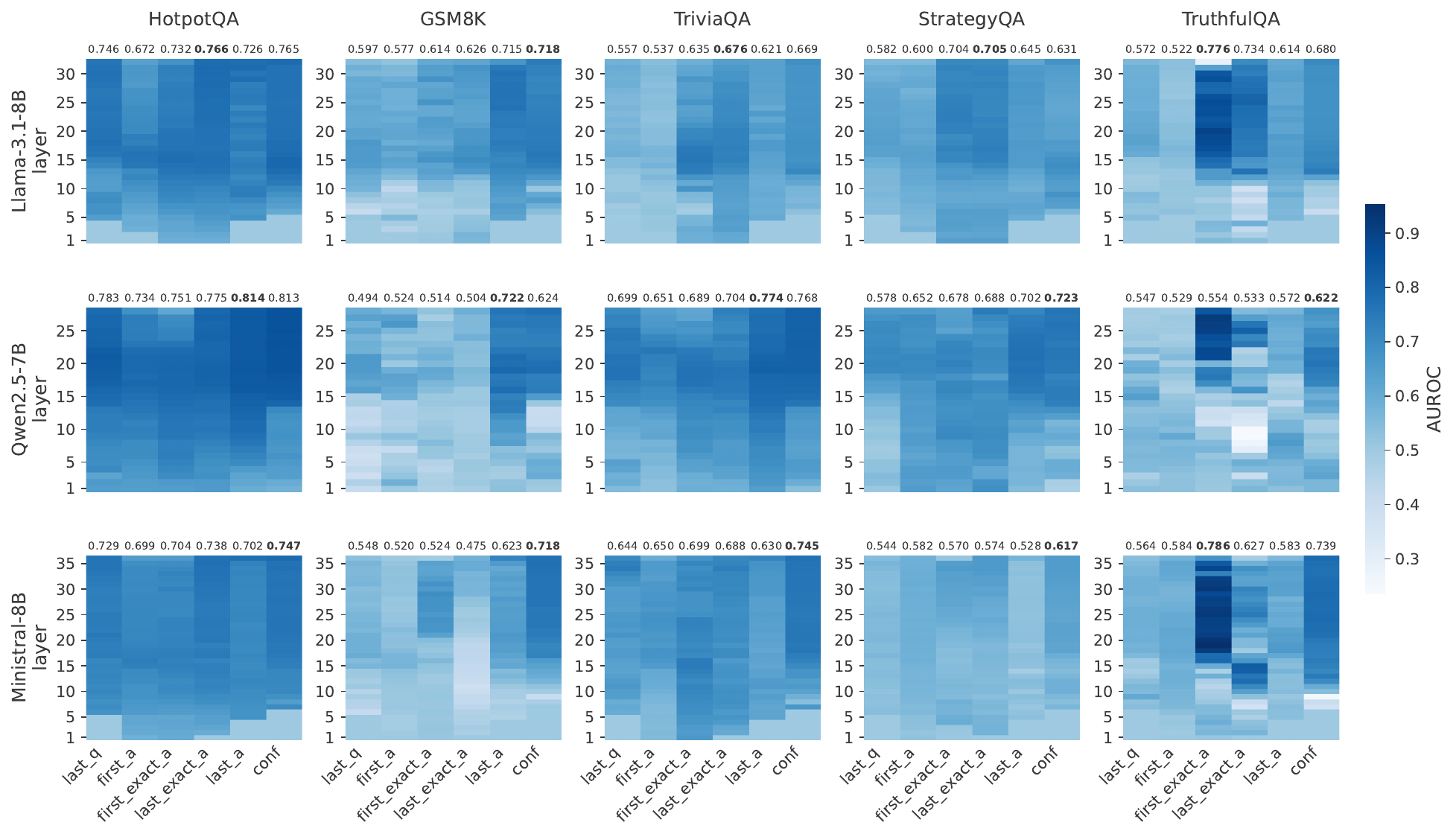}
  \caption{AUROC ($\uparrow$) of MLP calibrators trained on hidden states from each transformer layer (y-axis) and token position (x-axis); darker is better. Values above each column are medians across all layers, with the highest in bold. \textbf{conf} is the position used by \ourmethod. HotpotQA is in-distribution; the other four datasets are OOD.}
  \label{fig:layer_auroc_MLP}
\end{figure*}

We use 1,000 HotpotQA training examples to fit a calibrator on hidden states from each combination of transformer layer and one of six candidate token positions. We then evaluate each calibrator on the HotpotQA test set and four out-of-distribution (OOD) datasets. Figures~\ref{fig:layer_ece_logistic}--\ref{fig:layer_auroc_MLP} report the ECE and AUROC for the logistic and MLP calibrators, with the median across layers shown above each token position. Here, \textbf{conf} denotes the token position used by \ourmethod.

For in-distribution performance on HotpotQA, the median ECE values are close across token positions, and \textbf{conf} achieves the highest or near-highest median AUROC. Under OOD settings, calibrators trained on hidden states extracted from the \textbf{conf} position show more robust AUROC across layers (Figures~\ref{fig:layer_auroc_logistic} and~\ref{fig:layer_auroc_MLP}). 

\begin{table*}[b]
\centering
\footnotesize
\setlength{\tabcolsep}{3pt}
\resizebox{\textwidth}{!}{%
\begin{tabular}{llcccccccccccc}
\toprule
\multirow{3}{*}{\textbf{Method}} &
\multirow{3}{*}{\textbf{$\lambda$}} &
\multicolumn{2}{c}{\textbf{In-distribution}} &
\multicolumn{8}{c}{\textbf{Out-of-distribution (OOD)}} &
\multicolumn{2}{c}{\multirow{2.5}{*}{\shortstack{\textbf{OOD}\\\textbf{Average}}}} \\
\cmidrule(lr){3-4} \cmidrule(lr){5-12}
& & \multicolumn{2}{c}{\textbf{HotpotQA}} &
\multicolumn{2}{c}{\textbf{GSM8K}} &
\multicolumn{2}{c}{\textbf{TriviaQA}} &
\multicolumn{2}{c}{\textbf{StrategyQA}} &
\multicolumn{2}{c}{\textbf{TruthfulQA}} &
\multicolumn{2}{c}{} \\
\cmidrule(lr){3-4} \cmidrule(lr){5-6} \cmidrule(lr){7-8} \cmidrule(lr){9-10} \cmidrule(lr){11-12} \cmidrule(lr){13-14}
& & ECE $\downarrow$ & AUROC $\uparrow$ & ECE $\downarrow$ & AUROC $\uparrow$ & ECE $\downarrow$ & AUROC $\uparrow$ & ECE $\downarrow$ & AUROC $\uparrow$ & ECE $\downarrow$ & AUROC $\uparrow$ & ECE $\downarrow$ & AUROC $\uparrow$ \\
\midrule
\multirow{4}{*}{Logistic (w/logit)} & 0.0 & 0.044 & 0.735 & 0.111 & 0.722 & 0.136 & 0.692 & 0.191 & 0.632 & 0.093 & 0.689 & 0.133 & 0.684 \\
 & 0.001 & 0.044 & 0.735 & 0.111 & 0.722 & 0.136 & 0.692 & 0.191 & 0.632 & 0.091 & 0.689 & 0.132 & 0.684 \\
 & 0.01 & 0.045 & 0.735 & 0.108 & 0.723 & 0.134 & 0.692 & 0.194 & 0.633 & 0.091 & 0.689 & 0.132 & 0.684 \\
 & 0.1$^\dagger$ & 0.047 & 0.732 & 0.086 & 0.728 & 0.116 & 0.695 & 0.206 & 0.635 & 0.091 & 0.695 & 0.125 & 0.688 \\
\cmidrule(l{1pt}r{1pt}){1-14}
\multirow{3}{*}{MLP (w/logit; $d{=}4$)} & 0.0 & 0.035 & 0.717 & 0.049 & 0.739 & 0.099 & 0.703 & 0.228 & 0.648 & 0.111 & 0.703 & 0.122 & 0.698 \\
 & 0.001 & 0.031 & 0.708 & 0.073 & 0.730 & 0.127 & 0.709 & 0.247 & 0.655 & 0.087 & 0.710 & 0.134 & 0.701 \\
 & 0.01 & 0.040 & 0.729 & 0.075 & 0.748 & 0.093 & 0.691 & 0.164 & 0.657 & 0.181 & 0.691 & 0.128 & 0.697 \\
\cmidrule(l{1pt}r{1pt}){1-14}
\multirow{4}{*}{MLP (w/logit; $d{=}8$)} & 0.0 & 0.042 & 0.726 & 0.074 & 0.741 & 0.120 & 0.701 & 0.139 & 0.684 & 0.113 & 0.718 & 0.111 & 0.711 \\
 & 0.001 & 0.054 & 0.723 & 0.034 & 0.741 & 0.062 & 0.690 & 0.242 & 0.639 & 0.189 & 0.698 & 0.132 & 0.692 \\
 & 0.01 & 0.037 & 0.730 & 0.079 & 0.743 & 0.106 & 0.691 & 0.164 & 0.661 & 0.171 & 0.703 & 0.130 & 0.699 \\
 & 0.1$^\dagger$ & 0.034 & 0.710 & 0.087 & 0.740 & 0.091 & 0.705 & 0.286 & 0.640 & 0.077 & 0.728 & 0.136 & 0.703 \\
\cmidrule(l{1pt}r{1pt}){1-14}
\multirow{4}{*}{MLP (w/logit; $d{=}16$)} & 0.0 & 0.034 & 0.722 & 0.107 & 0.738 & 0.219 & 0.702 & 0.182 & 0.645 & 0.157 & 0.671 & 0.167 & 0.689 \\
 & 0.001 & 0.041 & 0.725 & 0.105 & 0.735 & 0.204 & 0.704 & 0.167 & 0.645 & 0.191 & 0.681 & 0.167 & 0.691 \\
 & 0.01 & 0.041 & 0.722 & 0.053 & 0.731 & 0.179 & 0.701 & 0.282 & 0.622 & 0.122 & 0.707 & 0.159 & 0.690 \\
 & 0.1 & 0.034 & 0.715 & 0.055 & 0.728 & 0.105 & 0.689 & 0.338 & 0.607 & 0.050 & 0.706 & 0.137 & 0.683 \\
\cmidrule(l{1pt}r{1pt}){1-14}
\multirow{4}{*}{Logistic (w/hs)} & 0.0 & 0.046 & 0.800 & 0.072 & 0.756 & 0.152 & 0.660 & 0.265 & 0.681 & 0.123 & 0.648 & 0.153 & 0.686 \\
 & 0.001 & 0.043 & 0.800 & 0.070 & 0.756 & 0.150 & 0.661 & 0.267 & 0.681 & 0.116 & 0.651 & 0.151 & 0.687 \\
 & 0.01 & 0.038 & 0.802 & 0.059 & 0.753 & 0.133 & 0.669 & 0.270 & 0.682 & 0.085 & 0.671 & 0.137 & 0.694 \\
 & 0.1$^\dagger$ & 0.037 & 0.795 & 0.045 & 0.742 & 0.076 & 0.679 & 0.234 & 0.677 & 0.035 & 0.694 & 0.098 & 0.698 \\
\cmidrule(l{1pt}r{1pt}){1-14}
\multirow{4}{*}{MLP (w/hs; $d{=}64$)} & 0.0 & 0.051 & 0.793 & 0.127 & 0.722 & 0.166 & 0.631 & 0.507 & 0.673 & 0.094 & 0.660 & 0.223 & 0.672 \\
 & 0.001 & 0.039 & 0.792 & 0.146 & 0.724 & 0.184 & 0.637 & 0.506 & 0.646 & 0.117 & 0.614 & 0.238 & 0.655 \\
 & 0.01 & 0.056 & 0.799 & 0.130 & 0.742 & 0.171 & 0.631 & 0.437 & 0.679 & 0.133 & 0.644 & 0.218 & 0.674 \\
 & 0.1 & 0.058 & 0.791 & 0.013 & 0.740 & 0.060 & 0.690 & 0.228 & 0.691 & 0.026 & 0.707 & 0.082 & 0.707 \\
\cmidrule(l{1pt}r{1pt}){1-14}
\multirow{4}{*}{MLP (w/hs; $d{=}128$)} & 0.0 & 0.051 & 0.801 & 0.079 & 0.738 & 0.128 & 0.661 & 0.422 & 0.680 & 0.056 & 0.642 & 0.171 & 0.680 \\
 & 0.001 & 0.055 & 0.800 & 0.078 & 0.736 & 0.111 & 0.662 & 0.417 & 0.685 & 0.071 & 0.653 & 0.169 & 0.684 \\
 & 0.01 & 0.036 & 0.801 & 0.071 & 0.742 & 0.088 & 0.674 & 0.342 & 0.692 & 0.050 & 0.679 & 0.138 & 0.697 \\
 & 0.1$^\dagger$ & 0.040 & 0.783 & 0.030 & 0.739 & 0.060 & 0.685 & 0.253 & 0.675 & 0.032 & 0.701 & 0.094 & 0.700 \\
\cmidrule(l{1pt}r{1pt}){1-14}
\multirow{4}{*}{MLP (w/hs; $d{=}256$)} & 0.0 & 0.050 & 0.791 & 0.093 & 0.724 & 0.209 & 0.641 & 0.501 & 0.655 & 0.117 & 0.640 & 0.230 & 0.665 \\
 & 0.001 & 0.043 & 0.791 & 0.079 & 0.723 & 0.195 & 0.628 & 0.480 & 0.660 & 0.112 & 0.633 & 0.217 & 0.661 \\
 & 0.01 & 0.033 & 0.801 & 0.076 & 0.742 & 0.194 & 0.645 & 0.419 & 0.664 & 0.104 & 0.645 & 0.198 & 0.674 \\
 & 0.1 & 0.045 & 0.796 & 0.029 & 0.748 & 0.088 & 0.680 & 0.236 & 0.687 & 0.027 & 0.698 & 0.095 & 0.703 \\
\bottomrule
\end{tabular}%
}
\caption{Ablation over L2 regularization strength $\lambda$ and MLP bottleneck dimension $d$ for our \textbf{\ourmethod} calibrators on \textbf{Llama}, using confidence logits (w/logit) and hidden states (w/hs) as input. $^\dagger$ denotes our main configuration.}
\label{tab:ablation_llama}
\end{table*}

\subsection{Ablation Studies}
\label{app:ablation}

We conduct ablation studies for \ourmethod by varying the L2 regularization strength $\lambda$ and the MLP bottleneck dimension $d$. All calibrators are trained on 1{,}000 samples from HotpotQA and evaluated on both the in-distribution HotpotQA test set and four OOD benchmarks. Tables~\ref{tab:ablation_llama}--\ref{tab:ablation_gemini} report the results. 

Regularization has little effect on logistic calibrators using confidence logits or log-probabilities, but it can substantially improve OOD calibration for hidden-state MLPs. For example, at $d{=}128$, increasing $\lambda$ from 0 to 0.1 reduces OOD-average ECE from 0.171 to 0.094 on Llama and from 0.199 to 0.062 on Ministral, with only small changes in OOD-average AUROC. Increasing the bottleneck dimension does not consistently improve performance: compact MLPs remain competitive across the evaluated models. The results therefore support moderate regularization and a compact bottleneck, while showing that no single configuration is best for every model and metric.

\begin{table*}[h!]
\centering
\footnotesize
\setlength{\tabcolsep}{3pt}
\resizebox{\textwidth}{!}{%
\begin{tabular}{llcccccccccccc}
\toprule
\multirow{3}{*}{\textbf{Method}} &
\multirow{3}{*}{\textbf{$\lambda$}} &
\multicolumn{2}{c}{\textbf{In-distribution}} &
\multicolumn{8}{c}{\textbf{Out-of-distribution (OOD)}} &
\multicolumn{2}{c}{\multirow{2.5}{*}{\shortstack{\textbf{OOD}\\\textbf{Average}}}} \\
\cmidrule(lr){3-4} \cmidrule(lr){5-12}
& & \multicolumn{2}{c}{\textbf{HotpotQA}} &
\multicolumn{2}{c}{\textbf{GSM8K}} &
\multicolumn{2}{c}{\textbf{TriviaQA}} &
\multicolumn{2}{c}{\textbf{StrategyQA}} &
\multicolumn{2}{c}{\textbf{TruthfulQA}} &
\multicolumn{2}{c}{} \\
\cmidrule(lr){3-4} \cmidrule(lr){5-6} \cmidrule(lr){7-8} \cmidrule(lr){9-10} \cmidrule(lr){11-12} \cmidrule(lr){13-14}
& & ECE $\downarrow$ & AUROC $\uparrow$ & ECE $\downarrow$ & AUROC $\uparrow$ & ECE $\downarrow$ & AUROC $\uparrow$ & ECE $\downarrow$ & AUROC $\uparrow$ & ECE $\downarrow$ & AUROC $\uparrow$ & ECE $\downarrow$ & AUROC $\uparrow$ \\
\midrule
\multirow{4}{*}{Logistic (w/logit)} & 0.0 & 0.119 & 0.722 & 0.277 & 0.345 & 0.273 & 0.704 & 0.154 & 0.699 & 0.278 & 0.602 & 0.245 & 0.587 \\
 & 0.001 & 0.119 & 0.722 & 0.276 & 0.345 & 0.273 & 0.704 & 0.154 & 0.699 & 0.278 & 0.602 & 0.245 & 0.587 \\
 & 0.01 & 0.117 & 0.722 & 0.278 & 0.347 & 0.272 & 0.704 & 0.154 & 0.700 & 0.275 & 0.604 & 0.244 & 0.589 \\
 & 0.1$^\dagger$ & 0.118 & 0.725 & 0.278 & 0.373 & 0.262 & 0.711 & 0.155 & 0.706 & 0.245 & 0.616 & 0.235 & 0.601 \\
\cmidrule(l{1pt}r{1pt}){1-14}
\multirow{4}{*}{MLP (w/logit; $d{=}2$)} & 0.0 & 0.136 & 0.723 & 0.072 & 0.832 & 0.240 & 0.770 & 0.057 & 0.711 & 0.201 & 0.701 & 0.142 & 0.754 \\
 & 0.001 & 0.136 & 0.723 & 0.071 & 0.832 & 0.240 & 0.769 & 0.057 & 0.711 & 0.201 & 0.701 & 0.142 & 0.754 \\
 & 0.01 & 0.136 & 0.723 & 0.064 & 0.833 & 0.237 & 0.770 & 0.060 & 0.712 & 0.196 & 0.702 & 0.140 & 0.754 \\
 & 0.1 & 0.137 & 0.727 & 0.096 & 0.832 & 0.223 & 0.771 & 0.081 & 0.717 & 0.132 & 0.703 & 0.133 & 0.756 \\
\cmidrule(l{1pt}r{1pt}){1-14}
\multirow{4}{*}{MLP (w/logit; $d{=}4$)} & 0.0 & 0.127 & 0.732 & 0.155 & 0.722 & 0.242 & 0.753 & 0.122 & 0.710 & 0.178 & 0.680 & 0.174 & 0.716 \\
 & 0.001 & 0.126 & 0.732 & 0.156 & 0.723 & 0.241 & 0.753 & 0.122 & 0.710 & 0.176 & 0.680 & 0.174 & 0.717 \\
 & 0.01 & 0.126 & 0.732 & 0.162 & 0.736 & 0.237 & 0.754 & 0.123 & 0.711 & 0.167 & 0.682 & 0.172 & 0.721 \\
 & 0.1$^\dagger$ & 0.141 & 0.732 & 0.192 & 0.789 & 0.216 & 0.761 & 0.122 & 0.723 & 0.108 & 0.683 & 0.160 & 0.739 \\
\cmidrule(l{1pt}r{1pt}){1-14}
\multirow{4}{*}{MLP (w/logit; $d{=}6$)} & 0.0 & 0.124 & 0.737 & 0.120 & 0.732 & 0.271 & 0.766 & 0.152 & 0.723 & 0.131 & 0.659 & 0.169 & 0.720 \\
 & 0.001 & 0.123 & 0.737 & 0.122 & 0.734 & 0.272 & 0.766 & 0.151 & 0.722 & 0.132 & 0.660 & 0.169 & 0.720 \\
 & 0.01 & 0.124 & 0.738 & 0.141 & 0.740 & 0.265 & 0.767 & 0.148 & 0.723 & 0.125 & 0.662 & 0.170 & 0.723 \\
 & 0.1 & 0.136 & 0.736 & 0.151 & 0.789 & 0.230 & 0.769 & 0.126 & 0.720 & 0.125 & 0.669 & 0.158 & 0.737 \\
\cmidrule(l{1pt}r{1pt}){1-14}
\multirow{4}{*}{Logistic (w/hs)} & 0.0 & 0.112 & 0.842 & 0.088 & 0.714 & 0.136 & 0.802 & 0.146 & 0.713 & 0.070 & 0.727 & 0.110 & 0.739 \\
 & 0.001 & 0.112 & 0.842 & 0.089 & 0.715 & 0.135 & 0.802 & 0.146 & 0.713 & 0.069 & 0.727 & 0.110 & 0.739 \\
 & 0.01 & 0.115 & 0.845 & 0.102 & 0.686 & 0.171 & 0.797 & 0.149 & 0.711 & 0.124 & 0.740 & 0.136 & 0.733 \\
 & 0.1$^\dagger$ & 0.105 & 0.844 & 0.111 & 0.705 & 0.131 & 0.800 & 0.130 & 0.717 & 0.041 & 0.733 & 0.103 & 0.739 \\
\cmidrule(l{1pt}r{1pt}){1-14}
\multirow{4}{*}{MLP (w/hs; $d{=}64$)} & 0.0 & 0.188 & 0.501 & 0.357 & 0.505 & 0.024 & 0.506 & 0.175 & 0.551 & 0.042 & 0.501 & 0.150 & 0.516 \\
 & 0.001 & 0.086 & 0.852 & 0.158 & 0.760 & 0.211 & 0.813 & 0.125 & 0.748 & 0.094 & 0.770 & 0.147 & 0.773 \\
 & 0.01 & 0.117 & 0.852 & 0.118 & 0.742 & 0.226 & 0.809 & 0.126 & 0.745 & 0.128 & 0.785 & 0.150 & 0.770 \\
 & 0.1 & 0.104 & 0.850 & 0.136 & 0.786 & 0.189 & 0.813 & 0.090 & 0.744 & 0.079 & 0.742 & 0.123 & 0.771 \\
\cmidrule(l{1pt}r{1pt}){1-14}
\multirow{4}{*}{MLP (w/hs; $d{=}128$)} & 0.0 & 0.104 & 0.853 & 0.140 & 0.765 & 0.230 & 0.814 & 0.128 & 0.746 & 0.130 & 0.763 & 0.157 & 0.772 \\
 & 0.001 & 0.097 & 0.853 & 0.148 & 0.757 & 0.222 & 0.811 & 0.129 & 0.746 & 0.142 & 0.776 & 0.160 & 0.773 \\
 & 0.01 & 0.101 & 0.853 & 0.146 & 0.728 & 0.207 & 0.806 & 0.126 & 0.746 & 0.139 & 0.783 & 0.155 & 0.766 \\
 & 0.1$^\dagger$ & 0.082 & 0.851 & 0.164 & 0.780 & 0.166 & 0.814 & 0.098 & 0.746 & 0.050 & 0.739 & 0.120 & 0.770 \\
\cmidrule(l{1pt}r{1pt}){1-14}
\multirow{4}{*}{MLP (w/hs; $d{=}256$)} & 0.0 & 0.099 & 0.845 & 0.119 & 0.785 & 0.209 & 0.815 & 0.106 & 0.744 & 0.075 & 0.705 & 0.127 & 0.762 \\
 & 0.001 & 0.121 & 0.852 & 0.097 & 0.744 & 0.261 & 0.808 & 0.136 & 0.750 & 0.146 & 0.774 & 0.160 & 0.769 \\
 & 0.01 & 0.095 & 0.854 & 0.137 & 0.736 & 0.216 & 0.809 & 0.134 & 0.743 & 0.153 & 0.787 & 0.160 & 0.769 \\
 & 0.1 & 0.115 & 0.849 & 0.161 & 0.791 & 0.186 & 0.815 & 0.097 & 0.744 & 0.086 & 0.736 & 0.132 & 0.772 \\
\bottomrule
\end{tabular}%
}
\caption{Ablation over L2 regularization strength $\lambda$ and MLP bottleneck dimension $d$ for our \textbf{\ourmethod} calibrators on \textbf{Qwen}, using confidence logits (w/logit) and hidden states (w/hs) as input. $^\dagger$ denotes our main configuration.}
\label{tab:ablation_qwen}
\end{table*}

\begin{table*}[h!]
\centering
\footnotesize
\setlength{\tabcolsep}{3pt}
\resizebox{\textwidth}{!}{%
\begin{tabular}{llcccccccccccc}
\toprule
\multirow{3}{*}{\textbf{Method}} &
\multirow{3}{*}{\textbf{$\lambda$}} &
\multicolumn{2}{c}{\textbf{In-distribution}} &
\multicolumn{8}{c}{\textbf{Out-of-distribution (OOD)}} &
\multicolumn{2}{c}{\multirow{2.5}{*}{\shortstack{\textbf{OOD}\\\textbf{Average}}}} \\
\cmidrule(lr){3-4} \cmidrule(lr){5-12}
& & \multicolumn{2}{c}{\textbf{HotpotQA}} &
\multicolumn{2}{c}{\textbf{GSM8K}} &
\multicolumn{2}{c}{\textbf{TriviaQA}} &
\multicolumn{2}{c}{\textbf{StrategyQA}} &
\multicolumn{2}{c}{\textbf{TruthfulQA}} &
\multicolumn{2}{c}{} \\
\cmidrule(lr){3-4} \cmidrule(lr){5-6} \cmidrule(lr){7-8} \cmidrule(lr){9-10} \cmidrule(lr){11-12} \cmidrule(lr){13-14}
& & ECE $\downarrow$ & AUROC $\uparrow$ & ECE $\downarrow$ & AUROC $\uparrow$ & ECE $\downarrow$ & AUROC $\uparrow$ & ECE $\downarrow$ & AUROC $\uparrow$ & ECE $\downarrow$ & AUROC $\uparrow$ & ECE $\downarrow$ & AUROC $\uparrow$ \\
\midrule
\multirow{4}{*}{Logistic (w/logit)} & 0.0 & 0.117 & 0.674 & 0.242 & 0.579 & 0.095 & 0.720 & 0.135 & 0.616 & 0.095 & 0.752 & 0.142 & 0.667 \\
 & 0.001 & 0.117 & 0.674 & 0.243 & 0.579 & 0.096 & 0.720 & 0.135 & 0.616 & 0.098 & 0.752 & 0.143 & 0.667 \\
 & 0.01 & 0.117 & 0.674 & 0.243 & 0.579 & 0.099 & 0.720 & 0.136 & 0.616 & 0.094 & 0.753 & 0.143 & 0.667 \\
 & 0.1$^\dagger$ & 0.118 & 0.676 & 0.247 & 0.584 & 0.104 & 0.721 & 0.138 & 0.619 & 0.085 & 0.761 & 0.143 & 0.671 \\
\cmidrule(l{1pt}r{1pt}){1-14}
\multirow{4}{*}{MLP (w/logit; $d{=}2$)} & 0.0 & 0.139 & 0.705 & 0.170 & 0.748 & 0.116 & 0.746 & 0.167 & 0.633 & 0.110 & 0.787 & 0.141 & 0.729 \\
 & 0.001 & 0.139 & 0.705 & 0.170 & 0.748 & 0.118 & 0.746 & 0.167 & 0.633 & 0.110 & 0.787 & 0.141 & 0.728 \\
 & 0.01 & 0.139 & 0.705 & 0.176 & 0.748 & 0.121 & 0.746 & 0.168 & 0.633 & 0.112 & 0.787 & 0.144 & 0.728 \\
 & 0.1 & 0.134 & 0.701 & 0.204 & 0.743 & 0.106 & 0.744 & 0.173 & 0.634 & 0.135 & 0.787 & 0.154 & 0.727 \\
\cmidrule(l{1pt}r{1pt}){1-14}
\multirow{4}{*}{MLP (w/logit; $d{=}4$)} & 0.0 & 0.120 & 0.686 & 0.266 & 0.681 & 0.081 & 0.734 & 0.144 & 0.636 & 0.112 & 0.782 & 0.151 & 0.708 \\
 & 0.001 & 0.123 & 0.687 & 0.266 & 0.682 & 0.085 & 0.735 & 0.141 & 0.636 & 0.109 & 0.782 & 0.150 & 0.709 \\
 & 0.01 & 0.120 & 0.686 & 0.264 & 0.681 & 0.089 & 0.735 & 0.146 & 0.636 & 0.120 & 0.783 & 0.155 & 0.709 \\
 & 0.1$^\dagger$ & 0.125 & 0.684 & 0.251 & 0.692 & 0.100 & 0.737 & 0.169 & 0.639 & 0.126 & 0.782 & 0.162 & 0.713 \\
\cmidrule(l{1pt}r{1pt}){1-14}
\multirow{4}{*}{MLP (w/logit; $d{=}6$)} & 0.0 & 0.135 & 0.684 & 0.298 & 0.651 & 0.116 & 0.730 & 0.145 & 0.635 & 0.100 & 0.759 & 0.165 & 0.694 \\
 & 0.001 & 0.118 & 0.689 & 0.278 & 0.676 & 0.079 & 0.733 & 0.144 & 0.633 & 0.089 & 0.770 & 0.148 & 0.703 \\
 & 0.01 & 0.121 & 0.691 & 0.272 & 0.680 & 0.094 & 0.733 & 0.141 & 0.633 & 0.085 & 0.773 & 0.148 & 0.705 \\
 & 0.1 & 0.125 & 0.691 & 0.263 & 0.688 & 0.113 & 0.735 & 0.159 & 0.634 & 0.111 & 0.777 & 0.162 & 0.708 \\
\cmidrule(l{1pt}r{1pt}){1-14}
\multirow{4}{*}{Logistic (w/hs)} & 0.0 & 0.171 & 0.807 & 0.152 & 0.731 & 0.105 & 0.785 & 0.157 & 0.645 & 0.337 & 0.780 & 0.188 & 0.735 \\
 & 0.001 & 0.161 & 0.805 & 0.091 & 0.744 & 0.073 & 0.783 & 0.136 & 0.652 & 0.316 & 0.799 & 0.154 & 0.744 \\
 & 0.01 & 0.167 & 0.804 & 0.047 & 0.751 & 0.028 & 0.780 & 0.093 & 0.655 & 0.259 & 0.808 & 0.107 & 0.748 \\
 & 0.1$^\dagger$ & 0.162 & 0.789 & 0.091 & 0.769 & 0.069 & 0.772 & 0.061 & 0.651 & 0.050 & 0.788 & 0.068 & 0.745 \\
\cmidrule(l{1pt}r{1pt}){1-14}
\multirow{4}{*}{MLP (w/hs; $d{=}64$)} & 0.0 & 0.203 & 0.596 & 0.212 & 0.543 & 0.044 & 0.549 & 0.171 & 0.574 & 0.022 & 0.701 & 0.112 & 0.592 \\
 & 0.001 & 0.162 & 0.807 & 0.184 & 0.733 & 0.097 & 0.770 & 0.103 & 0.635 & 0.249 & 0.783 & 0.158 & 0.730 \\
 & 0.01 & 0.181 & 0.803 & 0.053 & 0.739 & 0.046 & 0.773 & 0.124 & 0.636 & 0.243 & 0.797 & 0.116 & 0.736 \\
 & 0.1 & 0.168 & 0.792 & 0.064 & 0.766 & 0.060 & 0.772 & 0.073 & 0.649 & 0.067 & 0.786 & 0.066 & 0.743 \\
\cmidrule(l{1pt}r{1pt}){1-14}
\multirow{4}{*}{MLP (w/hs; $d{=}128$)} & 0.0 & 0.161 & 0.804 & 0.192 & 0.737 & 0.093 & 0.778 & 0.157 & 0.644 & 0.355 & 0.795 & 0.199 & 0.738 \\
 & 0.001 & 0.165 & 0.806 & 0.174 & 0.738 & 0.075 & 0.781 & 0.141 & 0.643 & 0.329 & 0.796 & 0.180 & 0.740 \\
 & 0.01 & 0.165 & 0.801 & 0.052 & 0.752 & 0.034 & 0.777 & 0.086 & 0.650 & 0.206 & 0.798 & 0.095 & 0.744 \\
 & 0.1$^\dagger$ & 0.179 & 0.786 & 0.067 & 0.768 & 0.073 & 0.768 & 0.064 & 0.645 & 0.043 & 0.784 & 0.062 & 0.741 \\
\cmidrule(l{1pt}r{1pt}){1-14}
\multirow{4}{*}{MLP (w/hs; $d{=}256$)} & 0.0 & 0.180 & 0.805 & 0.210 & 0.723 & 0.113 & 0.760 & 0.124 & 0.627 & 0.282 & 0.781 & 0.182 & 0.723 \\
 & 0.001 & 0.167 & 0.809 & 0.281 & 0.722 & 0.088 & 0.776 & 0.124 & 0.638 & 0.204 & 0.775 & 0.174 & 0.728 \\
 & 0.01 & 0.149 & 0.802 & 0.062 & 0.747 & 0.043 & 0.776 & 0.102 & 0.647 & 0.220 & 0.800 & 0.107 & 0.742 \\
 & 0.1 & 0.144 & 0.785 & 0.071 & 0.771 & 0.059 & 0.768 & 0.091 & 0.645 & 0.029 & 0.784 & 0.063 & 0.742 \\
\bottomrule
\end{tabular}%
}
\caption{Ablation over L2 regularization strength $\lambda$ and MLP bottleneck dimension $d$ for our \textbf{\ourmethod} calibrators on \textbf{Ministral}, using confidence logits (w/logit) and hidden states (w/hs) as input. $^\dagger$ denotes our main configuration.}
\label{tab:ablation_ministral}
\end{table*}

\newpage

\begin{table*}[h!]
\centering
\footnotesize
\setlength{\tabcolsep}{3pt}
\resizebox{\textwidth}{!}{%
\begin{tabular}{llcccccccccccc}
\toprule
\multirow{3}{*}{\textbf{Method}} &
\multirow{3}{*}{$\lambda$} &
\multicolumn{2}{c}{\textbf{In-distribution}} &
\multicolumn{8}{c}{\textbf{Out-of-distribution (OOD)}} &
\multicolumn{2}{c}{\multirow{2.5}{*}{\shortstack{\textbf{OOD}\\\textbf{Average}}}} \\
\cmidrule(lr){3-4} \cmidrule(lr){5-12}
& & \multicolumn{2}{c}{\textbf{HotpotQA}} &
\multicolumn{2}{c}{\textbf{GSM8K}} &
\multicolumn{2}{c}{\textbf{TriviaQA}} &
\multicolumn{2}{c}{\textbf{StrategyQA}} &
\multicolumn{2}{c}{\textbf{TruthfulQA}} &
\multicolumn{2}{c}{} \\
\cmidrule(lr){3-4} \cmidrule(lr){5-6} \cmidrule(lr){7-8} \cmidrule(lr){9-10} \cmidrule(lr){11-12} \cmidrule(lr){13-14}
& & ECE $\downarrow$ & AUROC $\uparrow$ & ECE $\downarrow$ & AUROC $\uparrow$ & ECE $\downarrow$ & AUROC $\uparrow$ & ECE $\downarrow$ & AUROC $\uparrow$ & ECE $\downarrow$ & AUROC $\uparrow$ & ECE $\downarrow$ & AUROC $\uparrow$ \\
\midrule
\multirow{4}{*}{Logistic (w/logprob)}
& 0.0    & 0.041 & 0.762 & 0.020 & 0.818 & 0.120 & 0.722 & 0.161 & 0.751 & 0.241 & 0.700 & 0.135 & 0.747 \\
& 0.001  & 0.036 & 0.766 & 0.020 & 0.816 & 0.109 & 0.722 & 0.168 & 0.748 & 0.208 & 0.707 & 0.127 & 0.748 \\
& 0.01   & 0.036 & 0.766 & 0.022 & 0.816 & 0.109 & 0.722 & 0.168 & 0.748 & 0.208 & 0.708 & 0.127 & 0.749 \\
& 0.1$^\dagger$ & 0.037 & 0.764 & 0.019 & 0.817 & 0.115 & 0.723 & 0.163 & 0.752 & 0.232 & 0.702 & 0.132 & 0.749 \\
\cmidrule(l{1pt}r{1pt}){2-14}
\multirow{4}{*}{MLP (w/logprob; $d{=}2$)}
& 0.0    & 0.012 & 0.500 & 0.394 & 0.500 & 0.159 & 0.500 & 0.221 & 0.500 & 0.020 & 0.500 & 0.199 & 0.500 \\
& 0.001  & 0.028 & 0.752 & 0.022 & 0.818 & 0.105 & 0.731 & 0.158 & 0.720 & 0.084 & 0.687 & 0.092 & 0.739 \\
& 0.01   & 0.040 & 0.773 & 0.026 & 0.818 & 0.099 & 0.732 & 0.176 & 0.751 & 0.120 & 0.743 & 0.105 & 0.761 \\
& 0.1    & 0.047 & 0.770 & 0.058 & 0.819 & 0.086 & 0.732 & 0.169 & 0.744 & 0.108 & 0.726 & 0.105 & 0.755 \\
\cmidrule(l{1pt}r{1pt}){2-14}
\multirow{4}{*}{MLP (w/logprob; $d{=}4$)}
& 0.0    & 0.031 & 0.760 & 0.027 & 0.821 & 0.107 & 0.733 & 0.151 & 0.736 & 0.092 & 0.685 & 0.094 & 0.744 \\
& 0.001  & 0.040 & 0.770 & 0.035 & 0.822 & 0.106 & 0.734 & 0.158 & 0.749 & 0.099 & 0.739 & 0.099 & 0.761 \\
& 0.01   & 0.036 & 0.767 & 0.036 & 0.821 & 0.098 & 0.732 & 0.162 & 0.741 & 0.110 & 0.735 & 0.102 & 0.757 \\
& 0.1$^\dagger$ & 0.039 & 0.768 & 0.050 & 0.820 & 0.094 & 0.732 & 0.164 & 0.742 & 0.096 & 0.732 & 0.101 & 0.757 \\
\cmidrule(l{1pt}r{1pt}){2-14}
\multirow{4}{*}{MLP (w/logprob; $d{=}6$)}
& 0.0    & 0.041 & 0.770 & 0.034 & 0.817 & 0.086 & 0.728 & 0.183 & 0.732 & 0.113 & 0.731 & 0.104 & 0.752 \\
& 0.001  & 0.042 & 0.772 & 0.019 & 0.815 & 0.091 & 0.727 & 0.186 & 0.745 & 0.107 & 0.747 & 0.101 & 0.759 \\
& 0.01   & 0.038 & 0.770 & 0.035 & 0.817 & 0.087 & 0.728 & 0.181 & 0.735 & 0.118 & 0.731 & 0.105 & 0.753 \\
& 0.1    & 0.045 & 0.771 & 0.048 & 0.817 & 0.087 & 0.730 & 0.173 & 0.746 & 0.134 & 0.727 & 0.111 & 0.755 \\
\bottomrule
\end{tabular}%
}
\caption{Ablation over L2 regularization strength $\lambda$ and MLP bottleneck dimension $d$ for our \textbf{\ourmethod} calibrators on \textbf{GPT}, using confidence log-probabilities (w/logprob) as input. $^\dagger$ denotes our main configuration.}
\label{tab:ablation_gpt}
\end{table*}

\begin{table*}[h!]
\centering
\footnotesize
\setlength{\tabcolsep}{3pt}
\resizebox{\textwidth}{!}{%
\begin{tabular}{llcccccccccccc}
\toprule
\multirow{3}{*}{\textbf{Method}} &
\multirow{3}{*}{$\lambda$} &
\multicolumn{2}{c}{\textbf{In-distribution}} &
\multicolumn{8}{c}{\textbf{Out-of-distribution (OOD)}} &
\multicolumn{2}{c}{\multirow{2.5}{*}{\shortstack{\textbf{OOD}\\\textbf{Average}}}} \\
\cmidrule(lr){3-4} \cmidrule(lr){5-12}
& & \multicolumn{2}{c}{\textbf{HotpotQA}} &
\multicolumn{2}{c}{\textbf{GSM8K}} &
\multicolumn{2}{c}{\textbf{TriviaQA}} &
\multicolumn{2}{c}{\textbf{StrategyQA}} &
\multicolumn{2}{c}{\textbf{TruthfulQA}} &
\multicolumn{2}{c}{} \\
\cmidrule(lr){3-4} \cmidrule(lr){5-6} \cmidrule(lr){7-8} \cmidrule(lr){9-10} \cmidrule(lr){11-12} \cmidrule(lr){13-14}
& & ECE $\downarrow$ & AUROC $\uparrow$ & ECE $\downarrow$ & AUROC $\uparrow$ & ECE $\downarrow$ & AUROC $\uparrow$ & ECE $\downarrow$ & AUROC $\uparrow$ & ECE $\downarrow$ & AUROC $\uparrow$ & ECE $\downarrow$ & AUROC $\uparrow$ \\
\midrule
\multirow{4}{*}{Logistic (w/logprob)}
& 0.0    & 0.112 & 0.726 & 0.090 & 0.673 & 0.140 & 0.608 & 0.046 & 0.757 & 0.080 & 0.688 & 0.089 & 0.681 \\
& 0.001  & 0.112 & 0.726 & 0.090 & 0.673 & 0.140 & 0.608 & 0.046 & 0.757 & 0.080 & 0.688 & 0.089 & 0.681 \\
& 0.01   & 0.112 & 0.727 & 0.090 & 0.673 & 0.139 & 0.608 & 0.046 & 0.756 & 0.081 & 0.688 & 0.089 & 0.682 \\
& 0.1$^\dagger$ & 0.110 & 0.731 & 0.089 & 0.679 & 0.138 & 0.611 & 0.048 & 0.756 & 0.082 & 0.689 & 0.089 & 0.684 \\
\cmidrule(l{1pt}r{1pt}){2-14}
\multirow{4}{*}{MLP (w/logprob; $d{=}2$)}
& 0.0    & 0.090 & 0.500 & 0.218 & 0.500 & 0.030 & 0.500 & 0.095 & 0.500 & 0.087 & 0.500 & 0.108 & 0.500 \\
& 0.001  & 0.121 & 0.746 & 0.061 & 0.770 & 0.141 & 0.618 & 0.030 & 0.719 & 0.064 & 0.682 & 0.074 & 0.697 \\
& 0.01   & 0.105 & 0.750 & 0.057 & 0.768 & 0.135 & 0.618 & 0.044 & 0.727 & 0.084 & 0.685 & 0.080 & 0.699 \\
& 0.1    & 0.104 & 0.750 & 0.080 & 0.761 & 0.131 & 0.616 & 0.052 & 0.733 & 0.080 & 0.699 & 0.086 & 0.702 \\
\cmidrule(l{1pt}r{1pt}){2-14}
\multirow{4}{*}{MLP (w/logprob; $d{=}4$)}
& 0.0    & 0.091 & 0.750 & 0.067 & 0.763 & 0.138 & 0.617 & 0.058 & 0.738 & 0.105 & 0.690 & 0.092 & 0.702 \\
& 0.001  & 0.091 & 0.750 & 0.067 & 0.763 & 0.138 & 0.617 & 0.058 & 0.738 & 0.105 & 0.690 & 0.092 & 0.702 \\
& 0.01   & 0.094 & 0.750 & 0.069 & 0.762 & 0.138 & 0.617 & 0.056 & 0.739 & 0.102 & 0.690 & 0.091 & 0.702 \\
& 0.1$^\dagger$ & 0.096 & 0.749 & 0.075 & 0.766 & 0.133 & 0.616 & 0.059 & 0.730 & 0.090 & 0.697 & 0.090 & 0.702 \\
\cmidrule(l{1pt}r{1pt}){2-14}
\multirow{4}{*}{MLP (w/logprob; $d{=}6$)}
& 0.0    & 0.130 & 0.742 & 0.115 & 0.716 & 0.123 & 0.610 & 0.069 & 0.717 & 0.085 & 0.688 & 0.098 & 0.683 \\
& 0.001  & 0.130 & 0.743 & 0.115 & 0.716 & 0.123 & 0.610 & 0.069 & 0.718 & 0.086 & 0.687 & 0.098 & 0.683 \\
& 0.01   & 0.120 & 0.747 & 0.088 & 0.717 & 0.138 & 0.612 & 0.050 & 0.741 & 0.072 & 0.693 & 0.087 & 0.691 \\
& 0.1    & 0.105 & 0.745 & 0.106 & 0.669 & 0.126 & 0.609 & 0.054 & 0.745 & 0.082 & 0.695 & 0.092 & 0.679 \\
\bottomrule
\end{tabular}%
}
\caption{Ablation over L2 regularization strength $\lambda$ and MLP bottleneck dimension $d$ for our \textbf{\ourmethod} calibrators on \textbf{Gemini}, using confidence log-probabilities (w/logprob) as input. $^\dagger$ denotes our main configuration.}
\label{tab:ablation_gemini}
\end{table*}

\end{document}